\PassOptionsToPackage{dvipsnames,table}{xcolor}
\documentclass{article}

\usepackage{tikz,lipsum,lmodern}
\usepackage[most]{tcolorbox}
\tcbuselibrary{breakable}
\usepackage{ulem}

\usepackage[10pt]{extsizes}
\usepackage[utf8]{inputenc}
\usepackage[T1]{fontenc}
\usepackage{amsmath,amssymb,amsthm,amsfonts}
\usepackage[numbers]{natbib}            
\makeatletter
\@ifundefined{ver@natbib.sty}{%
  \@namedef{ver@natbib.sty}{}}{}
\makeatother
\usepackage{helvet}   
\usepackage{graphicx}
\usepackage{enumitem}
\usepackage{caption}
\usepackage{tabularx}
\usepackage{pifont}

\newcommand{\authorblock}[1]{%
  \begin{center}
  {\authorfontsize #1}
  \end{center}
}
\newcommand{\authorrow}[1]{#1\\[0.3em]}
\newcommand{\affiliations}[1]{%
  \begin{center}
  {\affilfontsize #1}
  \end{center}
}

\newcommand{\aumark}[1]{\textsuperscript{#1}}

\newcommand{\authorfontsize}{\fontsize{11}{13}\selectfont}
\newcommand{\affilfontsize}{\fontsize{9}{11}\selectfont}

\usepackage{url}
\usepackage{subfigure}
\usepackage[subfigure]{tocloft}
\usepackage[dvipsnames,table]{xcolor}
\usepackage{hyperref}
\usepackage{mathtools}
\usepackage{relsize}
\usepackage{multirow}
\usepackage{booktabs}
\usepackage{bbding}
\usepackage{xspace}
\usepackage{adjustbox}
\usepackage{etoolbox}
\usepackage{algorithm}
\usepackage{algorithmic}
\usepackage{lmodern}
\usepackage{cleveref}
\usepackage{titletoc}
\usepackage{placeins}   

\usepackage[font=small,labelfont=bf]{caption}

\crefname{appendix}{supplementary information}{supplementary information}
\Crefname{appendix}{Supplementary Information}{Supplementary Information}

\usepackage{csquotes}
\usepackage{geometry}
\definecolor{lf2eblue}{HTML}{2c7bb6}
\definecolor{lf2eteal}{HTML}{008c95}      
\definecolor{lf2egold}{HTML}{c19f4a}
\definecolor{lf2eslate}{HTML}{2f3a4a}

\definecolor{ctxblue}{RGB}{185,205,228}
\definecolor{princgreen}{RGB}{175,208,183}
\definecolor{tracegray}{RGB}{208,208,215}
\definecolor{questbg}{RGB}{225,218,205}
\definecolor{ctxframe}{RGB}{110,145,180}
\definecolor{princframe}{RGB}{100,155,115}
\definecolor{traceframe}{RGB}{130,130,140}

\usepackage{listings}
\hypersetup{
   breaklinks=true,
   colorlinks=true,
   linkcolor=lf2eblue,
   citecolor=lf2eblue,
   urlcolor=gray
}

\apptocmd{\thebibliography}{\raggedright}{}{}

\makeatletter
\patchcmd{\@maketitle}{\LARGE \@title}{\fontsize{24}{30}\selectfont\@title}{}{}
\makeatother
\newcommand{\lfe}{DiME}
\newcommand{\store}{\mathcal{S}}

\newcommand{\piread}{\pi_{\text{read}}}

\newcommand{\Frozen}{\Theta}

\hypersetup{
  pdfauthor={Chen Jin et al.},
  pdftitle={Memory Enables Continual Improvement of Biomedical AI Agents},
  pdfsubject={Preprint. DiME (Distilled Memory Evolution), conceived and led by Chen Jin. Cite as: Jin, C. et al., 2026. Contact: chen.jin@astrazeneca.com},
  pdfkeywords={DiME, Distilled Memory Evolution, Chen Jin, continual improvement, AI agents, external memory, biomedical science}
}

\newcommand{\namens}{DiME}

\begin{document}

\title{\textbf{Memory Enables Continual Improvement of Biomedical AI Agents}}
\date{}
\maketitle
\vspace{-6em}

\authorblock{
  \authorrow{
    Chen Jin\aumark{1,$\dagger$,$*$},
    Kexin Xu\aumark{2,$*$},
    Hossein A.~Rahmani\aumark{4},
    Mozhgan Saeidi\aumark{1},
    Colleen McGregor\aumark{2},\\
    Chloe Hyun-Jung Lee\aumark{2},
    David Fawkner-Corbett\aumark{2},
    Chaeeun Lee\aumark{5},
    Meng Zhou\aumark{1},
    Liqun Zhao\aumark{2},
    Jamie Albert Park\aumark{1},
    Yishu Malhotra\aumark{1},
    Amrutha Saseendran\aumark{1},
    Emine Yilmaz\aumark{4},
    Dino Oglic\aumark{1},
    Tom Diethe\aumark{1},
    Chris Rands\aumark{1},
    Sergio Arredondo\aumark{1},
    Greet De Baets\aumark{1},
    Daniel Muthas\aumark{1},
    Daniel J.~B.~Marks\aumark{1},
    Daniel C. Alexander\aumark{4},\\
    Mihaela van der Schaar\aumark{6},
    Agne Antanaviciute\aumark{2},
    Ryutaro Tanno\aumark{3,$*$},
    Philip Teare\aumark{1,$\dagger$}
  }
}

\affiliations{
  \aumark{1}AstraZeneca \quad
  \aumark{2}University of Oxford \quad
  \aumark{3}Pathos AI \\
  \aumark{4}University College London \quad
  \aumark{5}University of Edinburgh \quad
  \aumark{6}University of Cambridge \\[0.3em]
  \aumark{$*$}These authors contributed equally. \\
  \aumark{$\dagger$}Correspondence to: chen.jin@astrazeneca.com, philip.teare@astrazeneca.com
}

\begin{abstract}
\noindent 
Scientific research is a cumulative endeavour, each investigation generating methodological knowledge that should inform the next. However, current AI scientific agents largely start each investigation from scratch and have limited ability to reliably accumulate capability from their own experience. This challenge is particularly prominent in biomedical science, where feedback is often missing, noisy or delayed, and where apparently plausible analytical decisions may only be shown to be incorrect through later independent or experimental validation. An agent must therefore decide what to keep from its experience before knowing whether it was correct.
Here we introduce Distilled Memory Evolution (DiME), an external memory with which fixed language-model agents continually improve from scientific experience, without model retraining or correct-answer labels. DiME scores each attempt with a language model that never sees the answer and distils well-supported experience into human-readable principles that describe analysis strategies and checks rather than answers.
On BioMysteryBench's open-ended bioinformatics problems on real data, DiME raises Claude Opus~5.5 to 85.6\%, above the best leaderboard entry, Claude Fable~5.2 (83.7\%), and lifts DeepSeek V4.1 Flash from 67.8\% to 76.7\%. Gains hold on six further benchmarks, and memory transfers between agents.
In Crohn's disease, principles learned on practice tasks change how the same agent analyses a published study's unseen data, and blinded experts prefer its interpretations to those made without DiME. Most drug targets it nominates keep their direction of change in an independent cohort of over 3,000 patients.
Because the memory is readable and checkable, DiME could help agents accumulate methodology in biomedical and other sciences where confirmation comes late.

\end{abstract}

\section{Introduction}
\label{sec:intro}

\begin{figure*}[htbp]
  \centering
  \includegraphics[width=.925\textwidth]{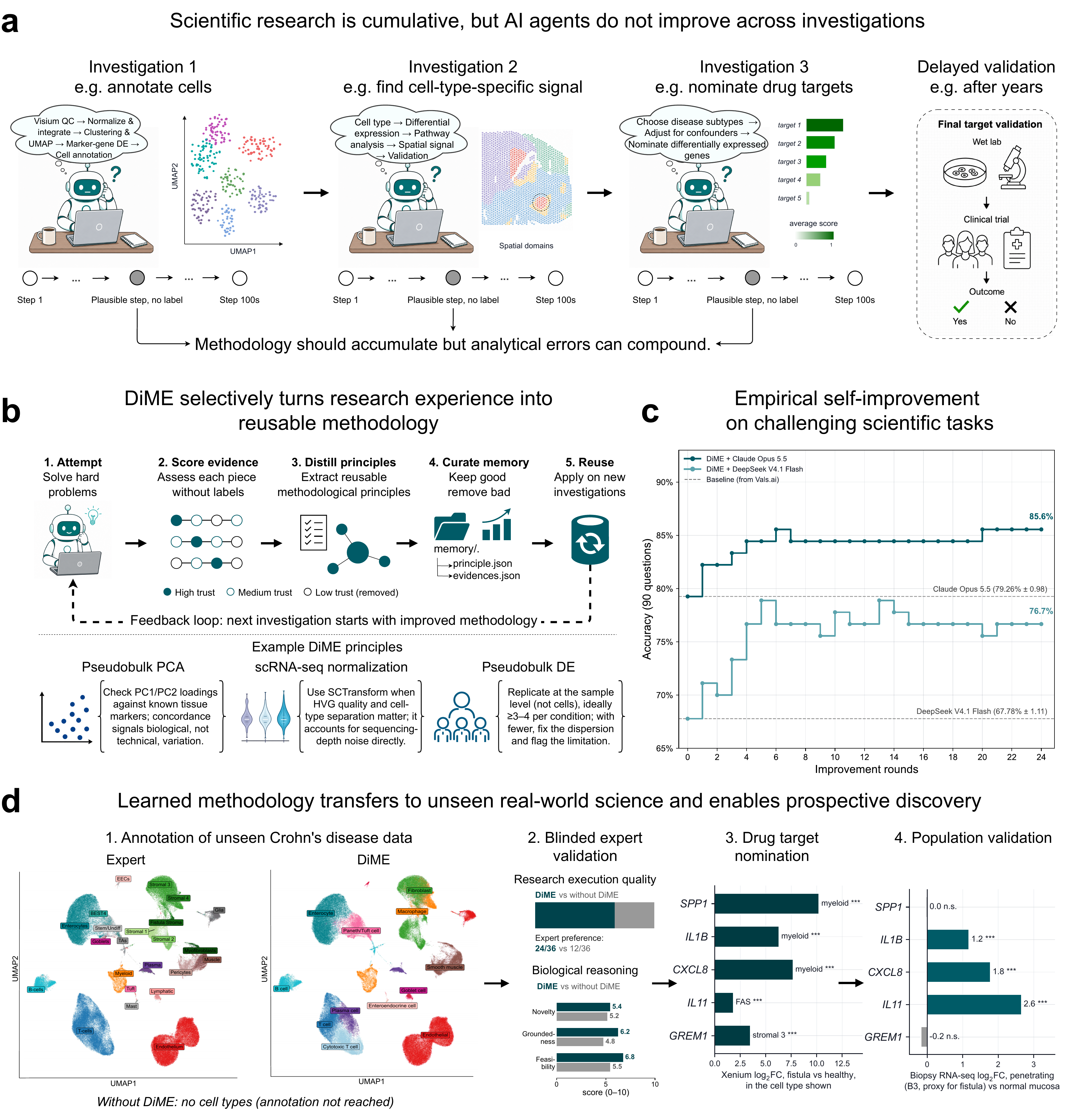}
  \caption{\textbf{Overview of key contributions.}
    \textbf{(a)}~Human scientists improve across investigations by retaining and revising methodological lessons, but biomedical feedback is often missing, noisy or delayed. Current AI agents lack a reliable mechanism for deciding which parts of past experience should be retained, revised or discarded under such feedback.
    \textbf{(b)}~\namens{} (Distilled Memory Evolution) selectively converts agent experience into reusable, auditable methodology by scoring evidence without labels, distilling reliable principles, removing low-trust experience, and reusing the resulting memory across investigations without updating model weights.
    \textbf{(c)}~On BioMysteryBench v11~\cite{anthropic_bmb}, 90 open-ended bioinformatics problems, DiME improves the frontier model Claude Opus 5.5 from 79.3\% to 85.6\% and lifts the weaker DeepSeek V4.1 Flash from 67.8\% to 76.7\%, close to unaided Gemini 4 Argon, without model retraining or answer labels. Dashed lines: Vals.ai baselines.
    \textbf{(d)}~Accumulated methodology can influence successive stages of a translational investigation in Crohn's disease.
    \textbf{d1}, on unseen scRNA-seq data~\cite{mcgregor2026spatial}, principles learned on tutorials and earlier tasks let the agent annotate cell types in broad agreement with the experts (both shown on DiME's embedding); without DiME, the agent did not reach annotation.
    \textbf{d2}, blinded domain experts rate the agent's answers to open-ended research questions and the research directions it proposes.
    \textbf{d3}, from its own Xenium spatial-transcriptomics annotations, DiME computes cell-type-resolved differential expression between fistula and healthy tissue and ranks candidate drug targets by the size and consistency of the change and by biological relevance; shown are its five top-ranked targets, each in the cell type DiME chose (BH-adjusted ${}^{***}P_{\mathrm{adj}}<0.001$; FAS, fistula-associated stromal fibroblasts).
    \textbf{d4}, in biopsy RNA-seq from the independent IBD Plexus cohort~\cite{ibdplexus2024}, three of these five are significantly higher in penetrating disease (Montreal B3), the cohort's closest counterpart to fistula, than in normal-appearing mucosa (89 Crohn's disease biopsies versus 2,292 normal-appearing biopsies from all IBD diagnoses, a third from ulcerative colitis; DESeq2; n.s., not significant); across all 60 DiME targets, 30 changed significantly in the same direction as in the spatial data.
    }
  \label{fig:overview}
\end{figure*}

Scientific progress depends not only on generating new evidence, but on learning from how that evidence was produced. Across successive investigations, scientists refine analytical strategies, identify failure modes, and develop methodological practices that shape what they do next. This cumulative refinement of methodology is central to scientific progress, particularly in biomedicine, where complex data, heterogeneous study designs and incomplete evidence often require repeated adaptation of how questions are analysed and validated.

Recent advances in large language models (LLMs) and AI agents have expanded the range of scientific tasks that can be performed autonomously. These systems can reason over scientific literature, analyse high-dimensional biological data, use computational tools and execute multi-step research workflows ~\cite{vamathevan2019applications,wang2024survey_agents,lu2024aiscientist,gottweis2025towards,biomni2025,bixbench2025}. Some systems have begun to participate in increasingly broad parts of the scientific process, from hypothesis generation to computational analysis and experimental planning. However, this progress has largely focused on what an agent can accomplish within an individual investigation. Much less is known about whether an AI agent can improve through the cumulative experience of conducting science itself.

The central difficulty is the nature of feedback in biomedical research, which is rarely immediate or complete. In mathematics and software engineering, automated verifiers can often provide rapid and unambiguous correctness signals~\cite{novikov2025alphaevolve,lightman2024lets,uesato2022solving}. 
Scientific investigations are different: ground truth may be noisy, only partially observed or unavailable until much later through independent analysis or experimental validation. Moreover, many analytical decisions are context-dependent. For example, in single-cell RNA-seq analysis, choices of normalisation, cluster marker identification and cell annotation depend on data composition, batch effects and the downstream question. Analytical choices may therefore appear individually plausible even when some are ultimately inappropriate. 
Consequently, methodological errors can propagate through a long workflow while still producing plausible results. A scientific trajectory can therefore contain both useful and misleading methodological decisions, especially when an analysis has no single correct answer. Learning from scientific experience requires the agent to decide what should be carried forward before the correctness of the investigation itself may be known.

External memory provides a natural mechanism to accumulate scientific experience across investigations while leaving the underlying model fixed. Recent work has shown that fixed agents can adapt through reflection, context management, reusable skills and memory~\cite{lewis2020retrieval,dong2024survey_icl,gepa2025,ace2025,ouyang2026reasoningbank,lee2026metaharness,xia2026rrsi,mementoskills2025,memrl2026}. Biomedical agents have also begun to reuse previously successful workflows and experience through memory-based mechanisms~\cite{bu2026empowering,zhu2026healthflow}. These approaches suggest that useful capability can accumulate without requiring every new lesson to be encoded through changes to model weights. External memory is particularly well-suited to scientific learning because acquired methodology remains explicit and viewable, is linked to the experience from which it arose, and can be revised as further evidence accumulates. A human overseer can therefore read what will guide the agent's future choices, trace it to its source, and check or correct it.

However, merely retaining more experiences does not necessarily produce better scientific reasoning~\cite{memoryarena2026,evomemory2025}. Long-horizon scientific trajectories can contain both useful methodological decisions and plausible but misleading ones. Accumulating complete trajectories without distinguishing between them risks propagating errors into future investigations~\cite{memento2025,memrl2026,tan2026scaling}. In our own test, a memory that kept every lesson distilled from earlier attempts, without curating them, gave a fixed agent no gain over having no memory at all (Figure~\ref{fig:transfer}e--g). Moreover, experience that is useful for one task may be overly specific for another, while initially plausible lessons may need to be updated, abstracted or discarded as evidence changes~\cite{ace2025,mementoskills2025,skillrl2026}. Existing agent memories keep what an outcome label, a benchmark score or a model judge calls a success~\cite{ace2025,ouyang2026reasoningbank,yu2026selfimprovementmemoryenablescontinual}, so a wrong label is stored with the experience. The key unresolved question is therefore not simply whether a scientific agent can remember previous investigations but whether it can determine what should persist, what should be forgotten, and what can be abstracted into reusable scientific principles when feedback on the investigations is missing, noisy or delayed.

Here, we introduce \textbf{Di}stilled \textbf{M}emory \textbf{E}volution (DiME), a framework that enables fixed language-model agents to continually improve from scientific experience without model retraining or correct-answer labels (Figure~\ref{fig:overview}). 
DiME breaks long-horizon research trajectories into individually assessable evidence: the answer each attempt reached and the procedures and checks it relied on. Three design choices address feedback that is missing, noisy or delayed. First, an LLM reviewer scores each attempt's methodological soundness without seeing the correct answer, so no label is needed to decide what to keep. Second, DiME is selective about what it writes, shows and forgets: only reliable evidence is used to write principles, rules from uncertain attempts are kept from spreading, a selector gives each task only the relevant principles, low-trust evidence is removed, and for each problem the memory keeps the answer that its repeated attempts support. Third, the retained evidence is distilled into reusable principles that describe analysis strategies and checks rather than answers, and each principle keeps a link to the attempts it came from, so that a mistaken judgement is not stored as an answer and a principle can be revised when later evidence arrives.
The resulting memory evolves across investigations while the underlying model remains unchanged.
Our key contributions are: 
\begin{itemize}
    \item We show that DiME pushes a frontier model further and lifts a weaker model close to it, without labels or weight updates. On BioMysteryBench v11, 90 open-ended bioinformatics problems with real data, DiME raises Claude Opus~5.5 to 85.6\%, above the best entry on the Vals.ai leaderboard, Claude Fable~5.2 (83.7\%), and lifts DeepSeek V4.1 Flash from 67.8\% to 76.7\%, close to unaided Gemini 4 Argon (Figure~\ref{fig:overview}c).
    \item We show that the gains hold under broad evaluation and that the learned memory transfers. On six further benchmarks DiME has the highest accuracy among the memory methods compared, ACE and ReasoningBank, with the lowest cost on the agentic biology benchmarks, and it improves all six combinations of agent harness and model we tested. Memory learned by one harness--model, or on one data split, also improves the others (Figure~\ref{fig:ml_results}).
    \item We show that methodology learned from bioinformatics practice tasks on public data helps reproduce published analyses on unseen data. On tasks built from a published Crohn's disease study, the learned principles change how the same agent analyses single-cell and spatial-transcriptomics data (Figure~\ref{fig:sci_annotation}), enabling analyses that baseline and documentation-only agents fail to complete (Figure~\ref{fig:overview}d1). Blinded domain experts prefer its interpretations of open-ended research questions and rate the research directions it proposes as more feasible and better grounded in the data (Figure~\ref{fig:overview}d2).
    \item We show that DiME goes beyond reproducing the published analysis. From its own cell annotations, it nominates drug targets by cell-type-resolved differential expression, where a baseline agent restates the literature. It then verifies them in an independent cohort, choosing more appropriate statistical methods than the baseline, and proposes 20 targets by combining spatial-transcriptomic, bulk RNA-seq and plasma-proteomic evidence (Figure~\ref{fig:sci_validation}).   
    In biopsy RNA-seq from that cohort, most of its targets changed in the same direction as in the spatial data when diseased tissue was compared with normal-appearing mucosa.
    Literature published after a fixed cutoff more often supports the nominations than not.
\end{itemize}
These results show that external memory, through selective retention and distillation of experience scored without labels, can accumulate and reuse scientific methodology to improve a fixed biomedical AI agent across successive scientific investigations.

\FloatBarrier

\section{Results}
\label{sec:results}

We first test whether DiME improves a frontier model and a weaker model on open-ended biomedical problems (Figure~\ref{fig:overview}c). We then test whether the gains hold across benchmarks, agent harnesses and models, and whether learned memory carries over between them (Figure~\ref{fig:ml_results}), and show how DiME builds its memory without labels (Figure~\ref{fig:transfer}). Finally, we test whether learned methodology helps reproduce published Crohn's disease analyses on unseen data (Figure~\ref{fig:sci_annotation}) and supports a step beyond by nominating drug targets and verifying them in an independent cohort (Figure~\ref{fig:sci_validation}).

\subsection{DiME pushes frontier models and lifts weaker ones to the frontier}
\label{sec:frontier}

We first ask \textit{whether memory can improve a frontier model on hard, open-ended biomedical problems}. BioMysteryBench v11~\cite{anthropic_bmb} contains 90 bioinformatics problems, each with real data and no answer options. DiME learns without labels: the model that writes its principles never sees the answers or the grades, which are used only for scoring.
With DiME, Claude Opus~5.5 reaches 85.6\% after 24 improvement rounds, above the same model on the Vals.ai leaderboard (79.3\%) and above the leaderboard's best entry, Claude Fable~5.2 (83.7\%)~\cite{vals_bmb} (Figure~\ref{fig:overview}c). DiME also lifts a weaker model, DeepSeek V4.1 Flash~\cite{xu2026deepseek}, from 67.8\% to 76.7\%, close to unaided Gemini 4 Argon. Here, Opus~5.5 writes the principles, so the weaker model improves from a stronger model's feedback, still without labels or changes to model weights. Label-free answer adoption also decides each problem's answer from memory of past attempts, choosing the one they most consistently support, so accuracy holds at its peak across later rounds (Section~\ref{sec:methods}).

\subsection{Gains hold across benchmarks, harness--models and data splits}
\label{sec:rigorous}

\begin{figure*}[!t]
    \centering
    \includegraphics[width=\linewidth]{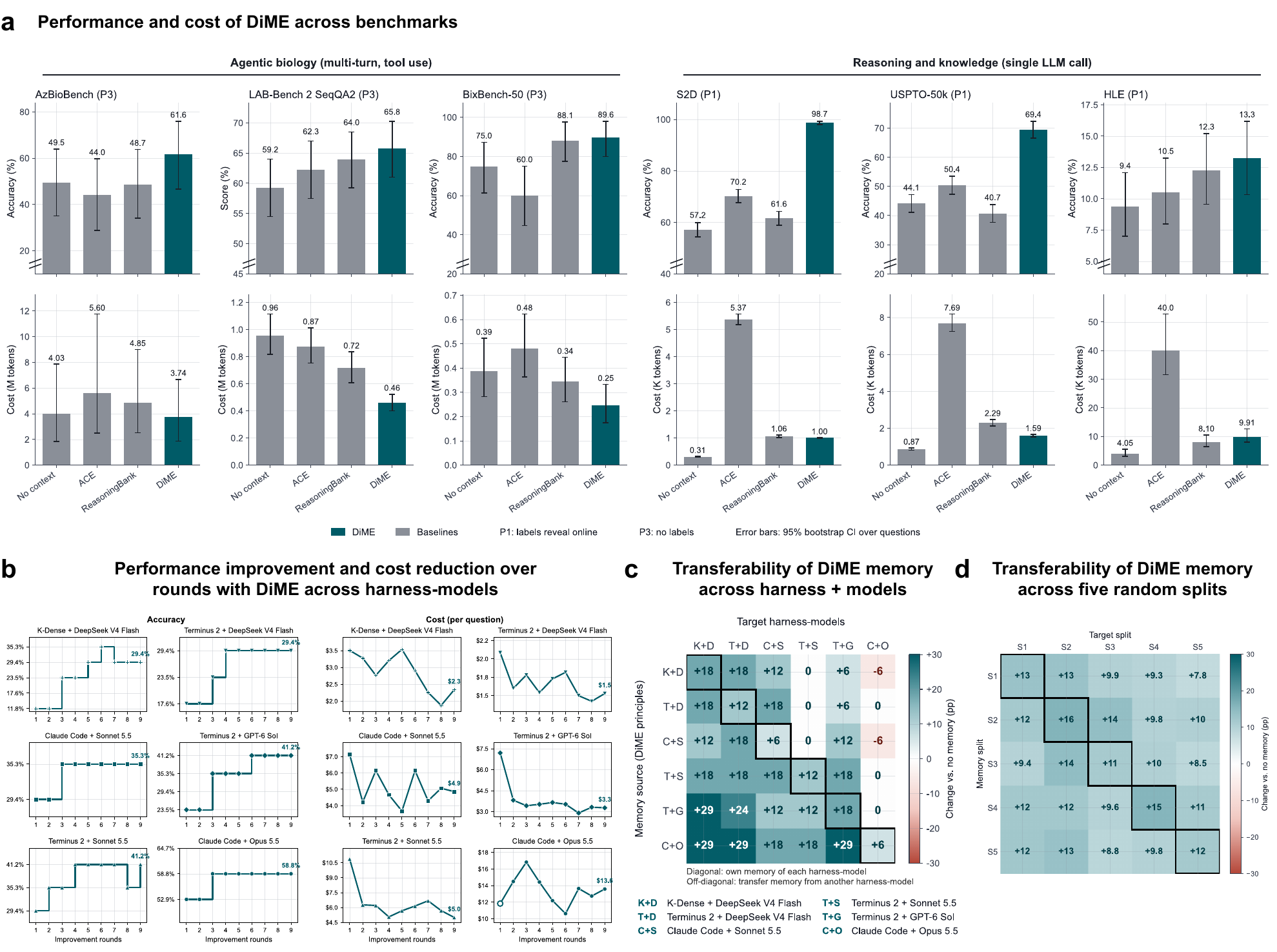}
    \caption{\textbf{DiME improves accuracy across benchmarks and harness--models, and its memory transfers between them.}
    \textbf{(a)}~Accuracy (top) and cost per correct answer (bottom) of DiME against no context, ACE~\cite{ace2025} and ReasoningBank~\cite{ouyang2026reasoningbank} on six benchmarks. In agentic biology (multi-turn, tool use), DiME lowers cost as it raises accuracy. In single-call reasoning and knowledge tasks, memory enters as extra context, so every memory method costs more than no context, and DiME costs less than ACE on all three.
    \textbf{(b)}~DiME improves accuracy across six harness--model combinations on the hard subset of BioMysteryBench v11~\cite{anthropic_bmb}, with the solver's cost per round, summed over its runs, falling in five of six.
    \textbf{(c)}~Memory transfers across harness--models and memory from stronger models helps weaker ones more than the reverse.
    \textbf{(d)}~Memory also transfers across five random splits of five pooled benchmarks.
    }
    \label{fig:ml_results}
\end{figure*}

We next ask \textit{whether the gains hold beyond one benchmark and one agent} (Figure~\ref{fig:ml_results}). We compared DiME with no memory and with two memory methods for LLM agents, ACE~\cite{ace2025} and ReasoningBank~\cite{ouyang2026reasoningbank}, on six benchmarks (Figure~\ref{fig:ml_results}a). Three are agentic biology benchmarks, in which the agent runs multi-step analyses with tools: AzBioBench, an internal benchmark of 30 problems across genomics, bulk and single-cell RNA-seq and other omics that has never been released, so its problems are not in any model's training data, LAB-Bench~2 SeqQA2~\cite{laurent2026labbench2} and BixBench-50~\cite{bixbench2025}. The other three are single-call reasoning and knowledge benchmarks: S2D~\cite{barman_symptom2disease_2023}, USPTO-50k~\cite{lowe2012extraction} and HLE~\cite{phan2025hle}. The two groups are run under different protocols because they differ in what feedback is available. Agentic problems are long and open-ended, so they are treated as in research: without answers, the agent revisits them over iterations and learns without labels. The single-call benchmarks hold many short questions, each answered once, so each label is revealed after the answer and can inform later unseen questions (Supplementary Figure~\ref{fig:exp_design}). DiME has the highest mean accuracy on all six, with the clearest margins on S2D and USPTO-50k. On the agentic benchmarks it also has the lowest cost per correct answer. On the single-call benchmarks every memory method adds cost, and DiME adds less than ACE. 

On the hard problems of BioMysteryBench v11, DiME improves accuracy for all six combinations of agent harness and model that we tested, and lowers cost in five of them (Figure~\ref{fig:ml_results}b).
The learned memory also carries over between harness--models: transferred from one to another, it improves the receiving harness--model in most cases. And memory from stronger models helps weaker ones more than the reverse: memory learned with Claude Opus~5.5 raises the other five combinations by 18 to 29 points (Figure~\ref{fig:ml_results}c). Likewise, memory learned on one random split of five pooled benchmarks (BixBench-50, AzBioBench, S2D, USPTO-50k and HLE) generalises to the other splits nearly as much as to its own (Figure~\ref{fig:ml_results}d). Memory learned on one benchmark can also help another: forced into every task of a different benchmark, it raised accuracy in 12 of 20 source--target pairs, mostly where its principles were relevant to the new tasks, and the losses came from principles that do not fit them (Supplementary Section~\ref{app:cross_benchmark}).

\subsection{How DiME builds a trustworthy memory without labels}
\label{sec:memory}

\begin{figure*}[!t]
    \centering
    \includegraphics[width=.98\linewidth]{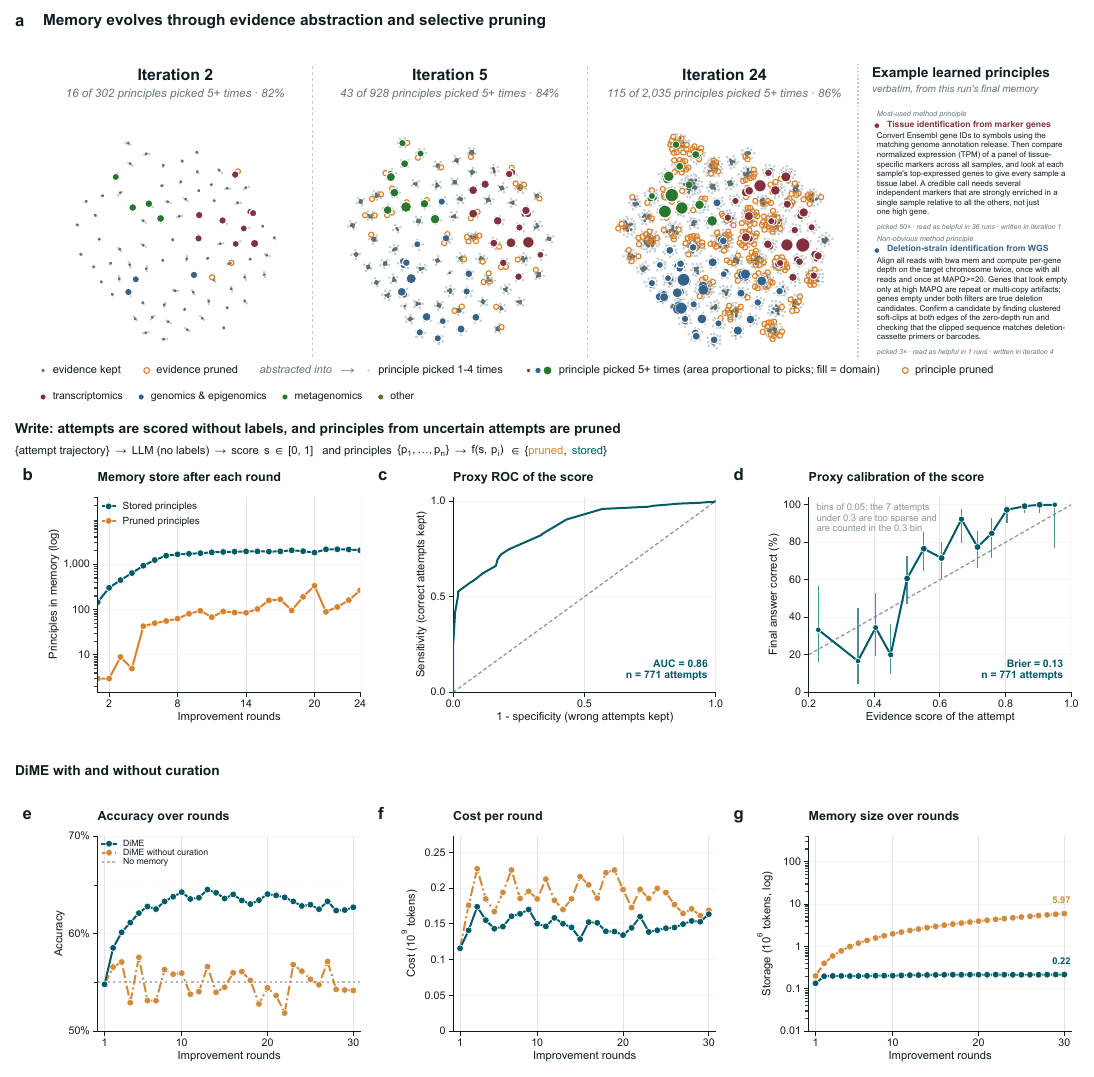}
    \caption{\textbf{DiME curates a compact memory without labels, and distilled lessons help only when curated.}
    \textbf{(a--d)}~Claude Code with Claude Opus 5.5 on BioMysteryBench v11~\cite{anthropic_bmb}.
    \textbf{(a)}~Evidence (finished attempts) is abstracted into principles over iterations; orange rings mark pruned evidence and principles. Right, two principles from the final memory.
    Each attempt is scored by an LLM without labels, and principles from uncertain attempts are pruned: kept in memory but not given to other problems.
    \textbf{(b)}~Stored and pruned principles in memory after each round.
    \textbf{(c,\,d)}~Checks of the score against the correctness of each attempt's final answer, graded afterwards and used only for these panels: the score separates correct from incorrect attempts (c) and tracks how often they are correct (d). Both are proxies, because a single principle has no ground truth of its own.
    \textbf{(e--g)}~Biomni with Qwen3.6-35B-A3B on a mixed stream of 458 tasks from LAB-Bench~2 SeqQA2, BixBench-50, S2D, USPTO-50k and HLE; no correct answer reaches either memory. DiME curates the lessons it distils: it scores each attempt for reliability without the answer and keeps lessons only from reliable attempts (gating), selects the few lessons relevant to each task (selection), merges and removes lessons that are redundant or never relevant (forgetting), and keeps for each task the answer its repeated attempts best support. DiME without curation distils every attempt with the same learner but keeps all lessons: nothing is gated, selected or removed, and no answer is chosen across rounds.
    \textbf{(f)}~Accuracy, averaged over the five benchmarks; dotted line, accuracy without memory.
    \textbf{(g)}~Model tokens per round.
    \textbf{(e)}~Memory size after each round.}
    \label{fig:transfer}
\end{figure*}

To show \textit{how DiME builds this memory without labels}, Figure~\ref{fig:transfer} follows Claude Opus~5.5 through its 24 rounds on BioMysteryBench v11. After each attempt, the LLM reviewer, here a reflection LLM that judges the attempt as a whole (Section~\ref{sec:methods}), scores it without labels and writes principles from it. Principles that would decide an answer are pruned when they come from a low-scoring attempt: they stay in memory but are not given to other problems (Figure~\ref{fig:transfer}a--b). Checked afterwards against the correctness of each attempt's final answer, the score separates correct from incorrect attempts (area under the ROC curve 0.86 in Figure~\ref{fig:transfer}c) and tracks how often they are correct (Figure~\ref{fig:transfer}d).
When the agent starts a new attempt, a selector gives it only the principles relevant to that problem and its data, chosen from the whole memory (Section~\ref{sec:methods}). Supplementary Section~\ref{app:case_studies} follows three problems on which the agent changed a wrong answer to the correct one after it was given principles written from earlier attempts on the same or another problem, and Supplementary Section~\ref{app:principle_taxonomy} describes what the retained principles encode.

Distilled lessons help only when they are curated. On a mixed stream of 458 tasks from five benchmarks, we ran the same agent (Biomni with Qwen3.6-35B-A3B) for 30 rounds with DiME and with DiME without curation, which distils every attempt with the same learner but keeps all lessons: nothing is gated, selected or removed, and no answer is chosen across rounds. No correct answer reached either memory (Figure~\ref{fig:transfer}e--g). Without curation, accuracy stayed at the level without memory, 8.4 points (95\% CI 6.2--10.7) below DiME over rounds 4--30, while the memory grew to 27 times the size of DiME's (Supplementary Section~\ref{app:mixed_stream}).

\subsection{Learned methodology helps reproduce published Crohn's disease analyses}
\label{sec:ibd_validation}

We next test \textit{whether methodology learned from prior experience transfers to unseen research tasks}. We chose Crohn's disease, a form of inflammatory bowel disease (IBD), and focused on its fistulae, abnormal tunnels between the intestine and other organs that are frequent and hard to treat~\cite{mcgregor2026spatial}. Large, well-characterised and independent datasets make this a proof-of-concept setting for both analysis and external validation. We first use a recent single-cell and spatial-transcriptomics study to test whether DiME helps the agent reproduce the analyses of human experts, who could also judge its work blind, and then the IBD Plexus patient cohort~\cite{ibdplexus2024} to test whether it helps the agent perform new analyses.

\begin{figure*}[!htp]
  \centering
  \includegraphics[width=0.98\textwidth]{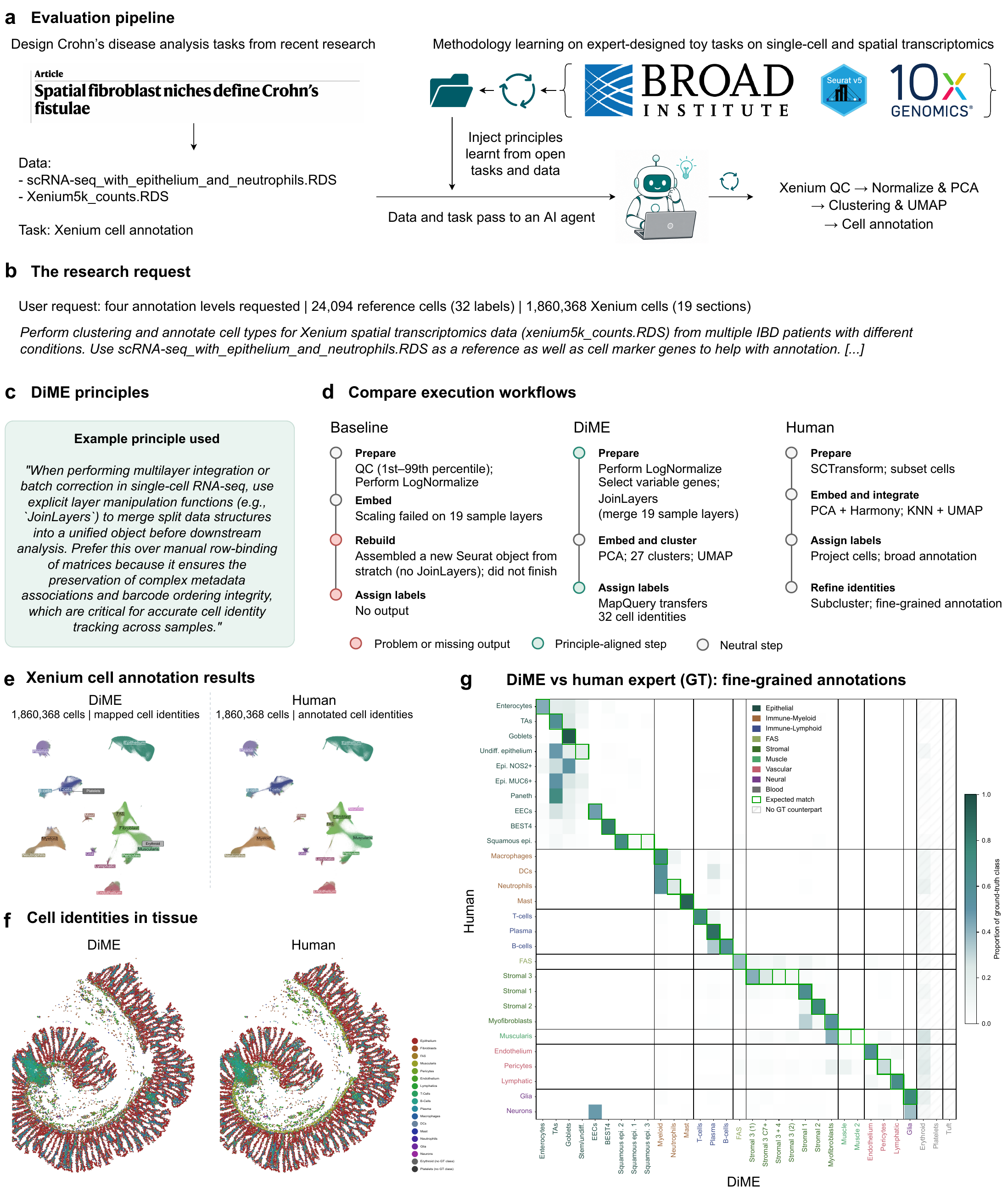}
  \caption{\textbf{Learned principles change how the same agent annotates unseen Crohn's disease Xenium data.}
    \textbf{(a)}~Study design. Principles learned on single-cell and spatial practice tasks, and refined without labels over the agent's own attempts at this task, were given to a fixed agent working on 20 unseen tasks built from a published Crohn's fistula study~\cite{mcgregor2026spatial} (Supplementary Section~\ref{app:ibd_validation_details}); shown here is one of the most analytically demanding.
    \textbf{(b)}~Research request (excerpt).
    \textbf{(c)}~An injected principle, learned on a single-cell practice task and applied here to spatial data.
    \textbf{(d)}~Executed workflows. After scaling failed, the baseline (no principles) tried to rebuild the data object from scratch and produced no annotation; DiME merged the sample layers with \texttt{JoinLayers}, as the principle in (c) recommends, and transferred fine reference labels. Human, the expert's workflow. Red, problem or missing output; green, step consistent with a principle.
    \textbf{(e)}~Xenium cell-type annotations by DiME and the human expert, on the UMAP from the expert analysis.
    }
  \label{fig:sci_annotation}
\end{figure*}

DiME first learned from a set of practice tasks on public data unrelated to Crohn's disease, covering standard bioinformatics analysis steps in single-cell and spatial transcriptomics, such as quality control, clustering and cell deconvolution. A domain expert who is part of the original study team then built Crohn's disease single-cell and spatial-transcriptomics tasks that reproduce parts of that \textit{Nature} study's analyses~\cite{mcgregor2026spatial} on its unseen data (Supplementary Section~\ref{app:ibd_validation_details}). On the most demanding of these, the long-running cell annotation of large-scale single-cell spatial-transcriptomics data from the Xenium platform, DiME also learned from its own attempts without labels, so the store used for Figure~\ref{fig:sci_annotation} held 89 principles: 47 from the practice tasks and 42 from these attempts (Supplementary Section~\ref{app:tutorial_training}).

The Crohn's disease tasks are substantially more open-ended than standard bioinformatics benchmarks. They require long-running, multi-step analysis of large, messy, and complex single-cell and spatial datasets from multiple patients, including Xenium data with more than eight million cells. They also involve methodological choices around data scaling, batch correction and disease-specific cell annotation. These tasks therefore provide a setting in which the agent must select and adapt methodology rather than simply executing a prescribed pipeline.

To isolate the effect of learned methodology, we compare DiME with a baseline agent that receives no principles. On the Xenium cell annotation task, the baseline agent produced no annotation: when scaling failed on the 19 separate sample layers of the data object, it tried to rebuild the object from scratch by combining the per-sample matrices by hand, a step that was still running when the 24-hour limit on a single step stopped it (Supplementary Section~\ref{app:tutorial_training}). DiME instead merged the sample layers with a dedicated function, following a principle learned on a single-cell practice task, and transferred 32 cell labels from the scRNA-seq reference (Figure~\ref{fig:sci_annotation}c,d). We then manually aggregated them into coarser levels based on biological hierarchy for visualisation (Figure~\ref{fig:sci_annotation}e--f). Before this aggregation, DiME's annotations reached 61.4\% accuracy against the expert annotations, with biology-matched labels (Figure~\ref{fig:sci_annotation}g). 
In a separate three-arm comparison on scRNA-seq annotation, which adds a documentation-only agent that receives links to bioinformatics tutorials, both the baseline and the documentation-only agent ran out of time clustering without reaching annotation, under the same eight-hour limit for all arms (Figure~\ref{fig:overview}d1). The principles that made the difference concerned validating cell identity with canonical markers instead of clustering first and annotating later (Supplementary Section~\ref{app:ibd_threearm}).

In blinded evaluation, four domain experts who are authors of the published Crohn's fistula study~\cite{mcgregor2026spatial} compared outputs from DiME with those of the same agent without DiME, working on the same data, on nine open-ended biological research questions. These questions are broader than the analysis tasks: they require the agent to plan and run an analysis and interpret its results, and some touch on open problems in fistula biology, such as the reasons for non-healing fistulae and how the epithelialisation of fistulae affects other cells. The DiME outputs were preferred in 67\% of expert judgements, with individual experts preferring DiME on 8, 7, 5 and 4 of the nine questions. In a tenth question, the research directions proposed by DiME received higher assessments than those of a literature-only agent without data access on data grounding and feasibility, with similar novelty (Figure~\ref{fig:overview}d2). These results suggest that DiME's learned methodology changes analytical decisions, downstream biological interpretation and hypothesis generation.

\subsection{Learned methodology enables translational discovery}
\label{sec:translational_pipeline}

\begin{figure*}[!htp]
  \centering
  \includegraphics[width=.9\textwidth]{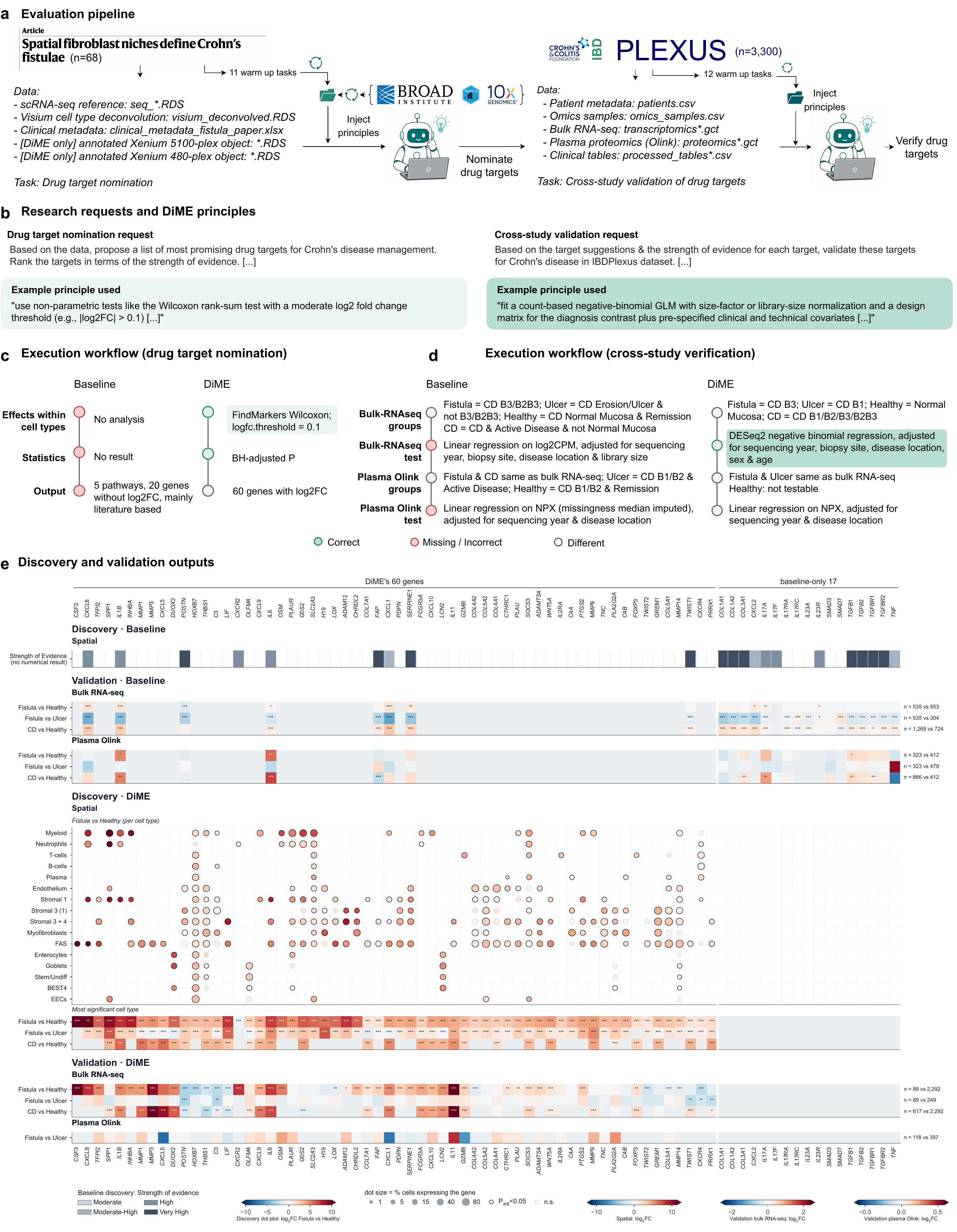}
  \caption{\textbf{Learned principles change how drug targets are nominated from spatial data and verified in an independent cohort.}
    \textbf{(a)}~Drug targets nominated from the spatial study are verified in IBD Plexus~\cite{ibdplexus2024}. DiME receives principles learned on warm-up tasks, listed in Supplementary Tables~\ref{tab:warmup_discovery} and~\ref{tab:warmup_plexus}.
    \textbf{(b)}~Research requests and one example principle per task.
    \textbf{(c)}~Nomination workflows.
    \textbf{(d)}~Cross-study verification workflows, one run per arm; each arm verified the targets of its own nomination. 
    \textbf{(e)}~Discovery and validation outputs. Genes are in columns (those DiME tested, then those only the baseline tested), contrasts in rows, and sample numbers at the right. Stars give BH-adjusted $P$ (${}^{***}P_{\mathrm{adj}}<0.001$, ${}^{**}P_{\mathrm{adj}}<0.01$, ${}^{*}P_{\mathrm{adj}}<0.05$). In the dot plot, size is the percentage of cells expressing the gene, a dark ring marks $P_{\mathrm{adj}}<0.05$ and colour is $\log_2$FC (Fistula versus Healthy). The baseline has no numerical spatial result. Effect scales differ between methods. Biomni with Qwen3.6-35B-A3B for nomination and Qwen3.8-27B for warm-up learning and verification.
    }
  \label{fig:sci_validation}
\end{figure*}

We then ask \textit{whether these analytical choices carry DiME beyond reproducing the published analysis, to nominating drug targets and testing them in an independent cohort} (Figure~\ref{fig:sci_validation}a). To test DiME end to end, each agent's nomination task used its own output from the Xenium annotation task; because the baseline failed that task, only DiME had cell annotations to work from.
Using the self-generated Xenium cell annotations, DiME ran per-cell-type Wilcoxon tests with the fold-change threshold stated in one of its principles to test whether a gene is upregulated in diseased tissue, and reported Benjamini--Hochberg-adjusted results. From these it nominated drug targets and ranked them by the size and consistency of the change across cell types and by biological relevance, placing \textit{SPP1}, \textit{IL1B}, \textit{CXCL8}, \textit{IL11} and \textit{GREM1} first (Figures~\ref{fig:overview}d3 and~\ref{fig:sci_validation}c,e). Several of these genes are implicated in fistula biology in the reference study, such as \textit{IL11} in fistula-associated stromal cells and \textit{SPP1} in macrophages~\cite{mcgregor2026spatial}. In comparison, the baseline agent restated targets known from the literature without computing new statistics, including targets already in clinical use such as TNF and IL23. Neither agent could assess druggability from these data. Because the two agents' inputs differ, we attribute to the principles only the choice of test and threshold, which were left open for the agent to design.

We then test whether these targets replicate in IBD Plexus, a prospective, multi-centre longitudinal IBD cohort ($n>3{,}000$) with biopsy bulk transcriptomics, plasma proteomics and clinical phenotyping~\cite{ibdplexus2024}. Each arm was asked to validate the targets it had nominated. Cross-study validation requires choosing biologically comparable groups across studies that differ in tissue compartment, assay modality, resolution, sampling and control definitions. Fistula-tract surgical resections have no direct counterpart in IBD Plexus, which contains patients with Crohn's disease, ulcerative colitis or unclassified IBD but no healthy controls, and only mucosal biopsies and plasma samples labelled with Montreal phenotype, mucosal appearance and disease activity. To prepare for these data, DiME first worked through 12 open-ended research questions on the cohort, without answers (Supplementary Table~\ref{tab:warmup_plexus}); the principles it learned formed the pool from which it selected 16 for the validation task, using the task text alone (Figure~\ref{fig:sci_validation}a).

DiME scored each tested target against its measured spatial direction of effect, whereas the baseline had no spatial result and assumed the direction of its genes (Figure~\ref{fig:sci_validation}d,e). In biopsy RNA-seq, 80\% of DiME's targets agreed in direction with their spatial effect for Crohn's disease versus normal-appearing mucosa, 62\% for fistula (proxied by penetrating phenotype) versus normal-appearing mucosa (30 of 60 significant in that direction) and 42\% for fistula versus ulcer (proxied by inflammatory phenotype), where none was significant (Figure~\ref{fig:sci_validation}e). DiME's fistula and ulcer groups contained Crohn's disease biopsies only, whereas its normal-appearing mucosa reference drew on all diagnoses, a third of it from ulcerative colitis, and its models did not adjust for diagnosis. For bulk RNA-seq, DiME fitted negative-binomial models (DESeq2) adjusted for clinical and technical covariates, following one of its selected principles, whereas the baseline fitted linear models on log$_2$CPM. DESeq2 is better suited here, because log$_2$CPM can rely heavily on the extreme counts of a few genes. DiME then ranked its 60 targets by combining this evidence from spatial transcriptomics, bulk RNA-seq and plasma proteomics with each target's therapeutic class, and proposed the top 20, led by \textit{IL11}. Plasma proteins reflect systemic rather than tissue-level processes, so the plasma data indicate whether a target is detectable in blood rather than validating it as a tissue target. The two arms defined the cohort groups differently, although both definitions are biologically reasonable (Supplementary Section~\ref{app:population_rerun}).
Each arm is a single run, and the arms differ in group definitions, covariates, number of genes tested and input table as well as in principles, so these differences are descriptive and we do not attribute them to the principles alone.

\paragraph{Literature published after a time cutoff strengthens the nominations.}
Concordance within IBD Plexus shows that the nominations reproduce in a second cohort, but not whether they add anything to what was already published. We therefore assessed ten of DiME's 60 targets against the literature with a cutoff of 30~June~2025, fixed before the analyses reported here. For each target, a literature review run by a language model agent (Claude Opus 5) under a fixed protocol separated pre- and post-cutoff sources, graded each source by evidence tier and direction, and assigned a verdict from a prespecified rubric (Supplementary Section~\ref{app:time_censored}). At the cutoff, none of the ten had human genetic-causal or interventional evidence in IBD, so each was still an open question. Of the 30 distinct sources published after the cutoff, half strengthened the case for their target and three weakened it. The baseline's targets came from the literature rather than from the data, so the hypotheses assessed here come from the DiME arm only. The assessment does not validate any target but indicates that the nominations addressed questions that were open at the cutoff, and that later work has more often moved towards them than away (Supplementary Section~\ref{app:time_censored_limits}).

\section{Discussion}
\label{sec:discussion}

The central result is that an external memory, written and read without labels, improves fixed agents on hard biomedical problems, from a frontier model to a weaker one, and across benchmarks and combinations of harness and model (Figures~\ref{fig:overview}c and~\ref{fig:ml_results}). These gains depend on curating the memory. With the same learner but without curation, distilled lessons gave no gain over no memory while the memory kept growing (Figure~\ref{fig:transfer}e--g). Unlike memories that keep what an outcome label or a model judge called a success~\cite{ace2025,ouyang2026reasoningbank,yu2026selfimprovementmemoryenablescontinual}, DiME's principles describe strategies and checks rather than answers, so a wrong judgement is not carried to other problems, and for each problem the memory keeps the answer that repeated attempts support.

A second result is that the retained information behaves as methodology rather than as a cache of previous answers. Memory learned by one harness--model improves others, memory learned on one random split improves held-out splits nearly as much as its own (Figure~\ref{fig:ml_results}c,d), and memory learned on one benchmark helps another where its principles are relevant to the new tasks (Supplementary Section~\ref{app:cross_benchmark}), which a cache of answers would not explain. The real-world IBD experiments extend this result: principles learned through practice-task execution alter the strategy chosen by the same fixed agent on unseen research tasks, enabling analyses that baseline and documentation-only agents fail to complete and improving biological interpretations judged by blinded domain experts. The relevant unit of learning is therefore not a final answer but a reusable scientific practice, such as how to select an analysis, validate an intermediate result, recognise a failure mode and revise the next attempt. 
Qualitative expert review suggested that principles emerging from open-ended research questions were often more nuanced than those learned from benchmark tasks. This places DiME in a different adaptation regime from model retraining: useful methodology can be acquired cheaply during ongoing inference, including from investigations without known answers, and retained explicitly in natural language. Its value therefore need not depend on broad transfer; task-specific principles remain useful when they can be learned as part of doing the research, while more general principles can be reused wherever the underlying methodology is shared.

The translational study shows why reusable methodology matters scientifically. A molecular finding does not pass automatically into a population cohort: disease labels, tissue compartments, assay modalities, resolutions, controls and processing pipelines can all change between studies. In a separate analysis of the same candidate targets and cohort, alternative but superficially reasonable mappings change directional agreement from 93\% to as low as 17\%, and some mappings reverse the apparent correlation altogether (Supplementary Table~\ref{tab:population_arms}). These failures are particularly dangerous because the pipeline still runs, the statistics can remain highly significant and the plots can look convincing. 
Cross-study validation is therefore itself a scientific inference problem. In our runs, what DiME changed at this stage was how targets were tested: it scored each target against its measured discovery effect and fitted count-based models with covariates (Figure~\ref{fig:sci_validation}d,e). With one run per arm, and arms that differ in group definitions and input as well as in principles, we cannot say that the principles alone changed the validation outcome. The self-assessed quality score is also too coarse to serve as a reliable stopping rule in this setting. We therefore view the population stage as a case study of methodological learning under weak feedback, rather than as a claim that cross-study validation has been automated.

The same result reframes the discovery pipeline in Figures~\ref{fig:sci_annotation} and~\ref{fig:sci_validation}. The important observation is not simply that DiME nominates targets such as \textit{IL11}, but that methodology learned earlier changes the evidence available later. Correct cell annotation determines which cell-specific signals can be observed; those signals shape target nomination; and the nominated targets determine what is subsequently tested in an independent population cohort and against later evidence. Errors or improvements can therefore propagate across investigations. This is closer to cumulative science than isolated benchmark optimisation: the scientific consequence of an earlier learning event is measured by whether it changes the quality and direction of subsequent research.

Governed external memory also changes how such agents could be deployed and used by scientists. Each principle can retain provenance to the trajectory and evidence from which it arose, can be read and checked by the scientists who oversee the agent, and can be revised, pruned or removed without changing model weights. This traceability is useful in regulated settings where methodological changes must remain attributable~\cite{vamathevan2019applications}, while also providing a machine-readable record of evolving scientific methodology. More broadly, DiME shifts part of the methodological burden from what must be specified in advance to what can be acquired through experience. Scientists may still provide tools, constraints and expert oversight, but need not anticipate every domain-specific analytical practice before an investigation begins; repeated research experience can instead be abstracted into reusable guidance about which approaches work, under what conditions and which failures to avoid.
This creates a mode of scientist--agent collaboration in which scientists can continue posing research questions without first specifying either the answer or all of the methodology required to reach it, while the agent progressively acquires that methodology through experience.

Several limitations point to future work. First, the label-free score is imperfect: it can rate confidently wrong reasoning highly, separates correct from incorrect attempts no better than the agent's own stated confidence, and the cohort experiments show that its quality score is too coarse to serve as a reliable stopping rule. Combining independent signals, such as structural verification, execution traces, cross-model agreement and calibrated abstention, is an important next step. Supplementary Section~\ref{app:negative} lists simpler additions that we tested and that did not raise accuracy. Second, our experiments test labels that are absent or, on the single-call benchmarks, correct and revealed after each answer. A comparison with label-using memories under noisy or late labels, and a way for DiME to use such labels, for example by weighting each by its estimated reliability, remain to be tested. Third, transfer depends on relevance. Retrieval is adequate for the relatively structured domains studied here, but an expanding memory spanning many investigations and domains will increasingly contain context-specific and potentially incompatible methodology; how to preserve such specialisation while supporting useful transfer remains an open problem. 
Fourth, when the model that writes the principles is stronger than the agent, as for DeepSeek V4.1 Flash, the gain partly reflects that model's knowledge, so this arm shows improvement from external feedback rather than self-improvement. 
Finally, the real-world discovery chain remains a case study. Its strongest contribution is to show how continual learning can alter successive stages of research, not to establish clinical efficacy of any nominated target.

\section{Conclusion}
\label{sec:conclusion}

We introduced DiME, a governed memory-evolution framework that enables fixed language-model agents to continually improve from scientific experience without model retraining or correct-answer labels. 
On open-ended biomedical problems it pushes a frontier model further and lifts a weaker model close to it; the gains hold across benchmarks and combinations of harness and model, and the learned memory transfers between them. In Crohn's disease, learned methodology helps reproduce published analyses on unseen data and supports a step beyond them, nominating drug targets and verifying them in an independent cohort. 
The population study also exposes the central difficulty of scientific self-improvement: evidence is incomplete and mappings between studies are themselves uncertain, so apparently sound analyses can fail silently. In this setting, DiME tested nominated targets against their measured discovery effects and chose count-based models with covariates, although one run per arm cannot show that this changed the validation outcome. DiME does not remove this uncertainty; it provides an explicit, auditable substrate through which an agent can retain, test and revise methodological lessons as evidence accumulates.
Nor can methodology replace missing biological information: no principle can reconstruct a tissue compartment that was never sampled, make an unmeasured protein observable or create a healthy control absent from the cohort.

More broadly, DiME suggests a different mode of scientist--agent collaboration: rather than requiring domain experts to pre-specify the skills needed for each analysis, scientists can pose increasingly complex research questions while the agent acquires, abstracts and reuses domain-specific methodology through experience. Such systems could reduce the expertise required to configure scientific agents and allow methodological knowledge to accumulate continuously across biomedical investigations. These results support a path from fixed scientific agents toward systems that improve through doing science while keeping the basis of that improvement inspectable.

\newpage
\section*{Code Availability}
The manuscript code, plotting scripts and experiment configuration files will be released with the final version.

\vspace{-2mm}
\section*{Data Availability}
\vspace{-2mm}
BioMysteryBench v11~\citep{anthropic_bmb}, LAB-Bench~2~\citep{laurent2026labbench2}, BixBench~\citep{bixbench2025}, S2D, USPTO-50k and HLE are public benchmarks; AzBioBench is an internal benchmark that has not been released. The 20 Crohn's disease tasks, built on the public data of ``Spatial fibroblast niches define Crohn's fistulae''~\cite{mcgregor2026spatial}, the definitions of the 102 tutorial tasks (34 and 68 in two curricula, on other public data) and the scoring rubrics are described in Supplementary Section~\ref{app:ibd_validation_details} and will be released with the code.
The SPARC IBD data are available upon approved application to Crohn's \& Colitis Foundation IBD Plexus (\url{https://www.crohnscolitisfoundation.org/ibd-plexus}).
Run manifests, context stores, provenance graphs and W\&B metadata are maintained in the project experiment archive and will be packaged for release after de-identification and internal review.

\vspace{-2mm}
\section*{Acknowledgements}
\vspace{-2mm}
We thank colleagues and collaborating agents who contributed to the experiment design, infrastructure, visualisation and manuscript audits, and all AzBioBench contributors and collaborators. Compute was provided by internal research infrastructure.
The results published here are in whole or part based on data obtained from the IBD Plexus program of the Crohn's \& Colitis Foundation.

\vspace{-2mm}
\section*{Author contributions}
\vspace{-2mm}

C.J. conceived and initiated the study and led the project throughout its development. 
C.J. and R.T. contributed to development of the research direction; R.T. provided continuing scientific and strategic guidance on the study design and publication strategy. 
C.J. invented and developed the methodology, designed and implemented the computational framework, and designed and executed the computational experiments and benchmark evaluations. 
K.X. led the biological and real-world study design, including the bioinformatics training tasks, Crohn's disease single-cell and spatial-transcriptomics studies, blinded expert evaluation, population-cohort validation and time-censored evaluation. 
K.X. also contributed to benchmark experiment and evaluation design and reviewed learned biological principles, including recommending deduplication of the real-world principle pool.
C.J. implemented and executed the real-world computational analyses. 
C.J. and K.X. analysed and interpreted the biological and population-level results, with K.X. providing domain interpretation and guiding subsequent experimental directions. 
C.M., C.H.-J.L., D.F.-C. and A.A. contributed clinical and biological expertise and performed blinded expert evaluation. A.A. additionally provided senior biological supervision and domain guidance for the Crohn's disease task design and analyses.
G.D.B., D.Mu. and D.J.B.M. contributed IBD domain expertise, sponsored access to the IBD Plexus data and reviewed the IBD Plexus study results.
J.A.P. contributed to preparation of benchmark resources. M.Z., L.Z. and Y.M. contributed to internal benchmarking. C.R. led the development of AzBioBench, and S.A. contributed to it.
C.J. coordinated the project, collaborators and computational resources. 
P.T. supervised and sponsored the project and provided resources. 
R.T., D.O. and T.D. provided senior scientific and strategic guidance.
M.v.d.S. provided senior scientific guidance, including direction to strengthen the biological validation.
D.C.A. provided senior scientific and strategic guidance on the scientific framing and positioning of the study.
C.J. wrote the original manuscript and led manuscript preparation and revision. 
K.X. drafted the biological and real-world study sections and provided revisions to other sections. 
R.T. critically reviewed the manuscript throughout its development and directly revised key sections. 
H.A.R. critically reviewed the full main manuscript. 
C.L. reviewed the main manuscript. 
M.S. critically reviewed the full main manuscript and Supplementary Information. 
M.Z., A.S. and E.Y. reviewed parts of the manuscript and provided scientific feedback. 
D.O. and T.D. critically reviewed the full manuscript.
M.v.d.S. critically reviewed the manuscript and provided detailed feedback on the scientific direction and biological validation.
D.C.A. critically reviewed the full manuscript and provided detailed feedback on the scientific framing, interpretation and presentation.
All authors discussed the results and contributed to the final manuscript.

\vspace{-2mm}
\section*{Competing Interests}
\vspace{-2mm}
C.J., M.S., M.Z., J.A.P., Y.M., A.S., D.O., T.D., C.R., S.A., G.D.B., D.Mu., D.J.B.M. and P.T. are employees of AstraZeneca and may own stock or stock options in AstraZeneca. The remaining authors declare no competing interests.

\clearpage
\bibliographystyle{unsrtnat}
\bibliography{ref}

\clearpage
\section*{Methods}
\label{sec:methods}

\begin{figure*}[htbp]
  \centering
  \includegraphics[width=0.98\textwidth]{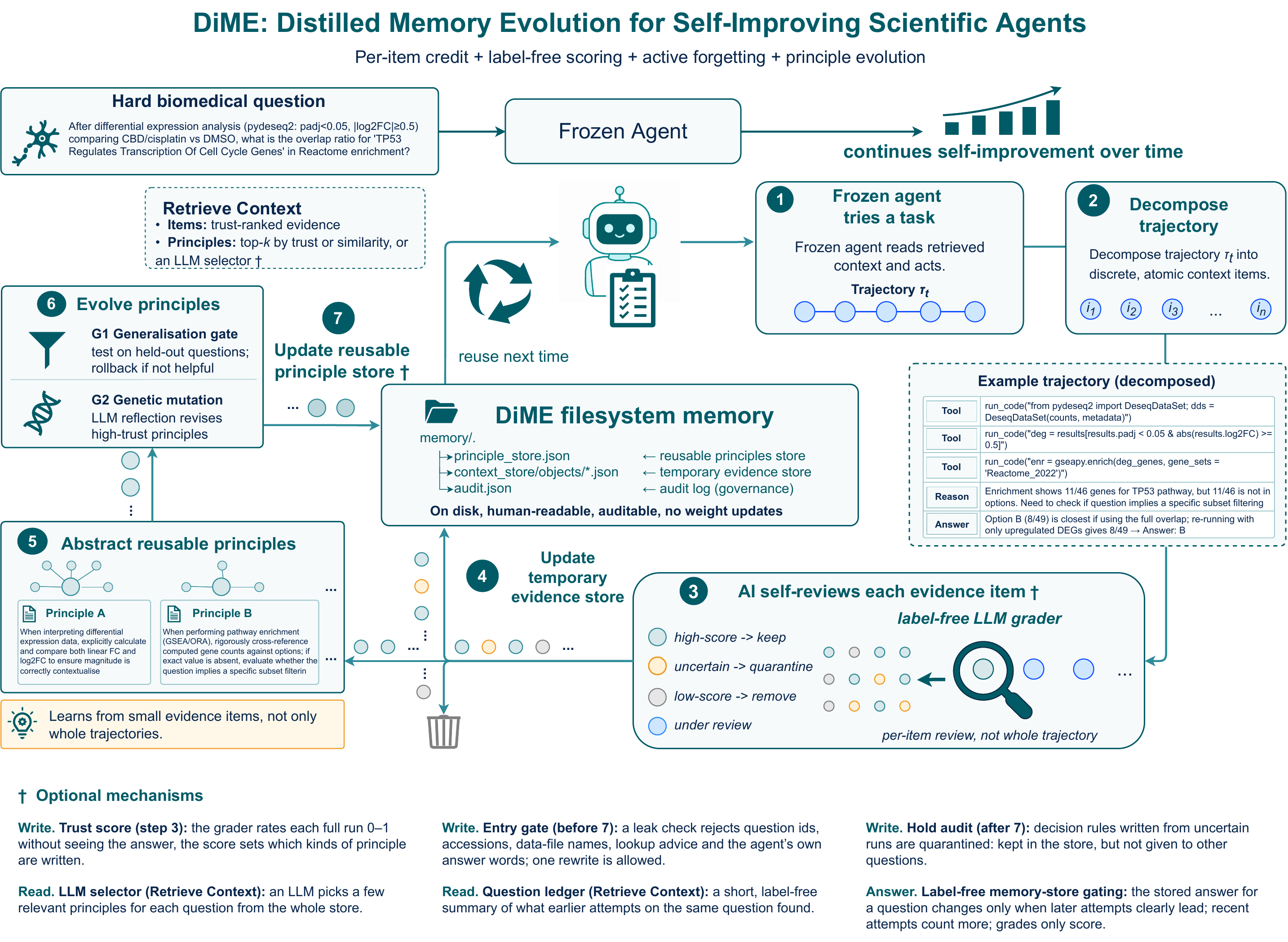}
  \caption{\textbf{One \namens{} iteration.}
  A fixed agent attempts a task with context retrieved from an external filesystem memory (1). The attempt is decomposed into evidence items (2), which an LLM reviews without seeing the answer (3); reliable items are kept, uncertain ones quarantined and unreliable ones removed (4). Reliable evidence is abstracted into reusable principles (5), which a generalisation gate and LLM revision keep useful over iterations (6), before the principle store is updated (7) and read again on the next task. No model weights change, and every item keeps its provenance. Mechanisms marked $\dagger$ are optional and are used for long, open-ended problems (Section~\ref{sec:score}).}
  \label{fig:method}
\end{figure*}

Figure~\ref{fig:method} summarises one \namens{} iteration. The memory is a filesystem of human-readable objects, so every evidence item and principle can be inspected, traced, revised or removed. Implementation details are given in Supplementary Section~\ref{app:extended_methods}.

\subsection{Problem formulation}
\label{sec:problem}

We consider a fixed language-model agent $\Phi_{\Frozen}$ that receives a task instance $x_t$ and produces an output conditioned on context read from an external memory, the store $\store_t$. The model weights $\Frozen$ remain fixed throughout, and learning occurs only through the store. At each iteration, a read policy selects context, the agent acts, and an update operator changes the store:

\begin{equation}
\label{eq:formulation}
c_t = \piread(x_t,\store_t;\theta), \qquad
(\xi_t,y_t) = \Phi_{\Frozen}(x_t,c_t), \qquad
\store_{t+1} = U(\store_t,x_t,\xi_t,y_t,r_t),
\end{equation}

where $\xi_t$ is the execution trace, $r_t$ is the available feedback signal, and $U$ comprises scoring, curation and principle evolution. The objective is to improve task performance over repeated investigations while keeping $\Frozen$ fixed:

\begin{equation}
\label{eq:objective}
\max_{\theta,U}\;\mathbb{E}_{x\sim\mathcal{D}}
\left[\sum_{t=1}^{T}\gamma^{t-1}\,\mathrm{perf}(y_t,y^*)\right].
\end{equation}

For scientific tasks, $r_t$ is often missing, noisy or delayed. The target $y^*$ is used only to score the agent. In the label-free setting it never reaches $U$, and the memory is updated from signals derived from the agent's own trajectory. This distinguishes \namens{} from fine-tuning or reinforcement learning over model weights.

\subsection{Write: scoring evidence and curating memory}
\label{sec:store}
\label{sec:score}

The store holds two kinds of readable object: evidence, which records what an attempt did and found, and principles, compact methodological rules abstracted from reliable evidence. Each object keeps a trust score $\tau_i\in[0,1]$, its source task and iteration, and its feedback history, stored as versioned JSON files with an audit log.

After an attempt, the trajectory is decomposed into evidence items, such as tool calls, reasoning steps and answers, initialised at neutral trust $\tau_i=0.5$. A long scientific attempt may contain useful intermediate computations even when its final answer is wrong, or misleading reasoning inside an otherwise successful attempt, so each item is scored separately. An LLM reviews each item for methodological soundness without access to the correct answer and returns $r_i\in\{+1,0,-1\}$. Trust is updated asymmetrically,

\begin{equation}
\label{eq:trust_update}
\tau_i \leftarrow
\begin{cases}
\min(1,\;\tau_i+\alpha_+(1-\tau_i)) & \text{if } r_i>0,\\
\max(\epsilon,\;\tau_i\beta_-) & \text{if } r_i\leq 0,
\end{cases}
\end{equation}

with $\alpha_+=0.05$ and $\beta_-=0.80$. Decay is faster than growth because a misleading item can contaminate many later attempts, whereas useful evidence is re-established through repeated use: at neutral trust, one negative review lowers trust as much as four positive reviews raise it. Items with $\tau_i<0.1$ are removed, items with $0.1\leq\tau_i<0.3$ are kept for provenance but not retrieved, and items with $\tau_i\geq0.3$ remain eligible for reuse and abstraction.

\paragraph{Optional write mechanisms$^{\dagger}$.} Long, open-ended problems produce attempts that are optionally judged as a whole. Here a reflection LLM reads the question, the agent's final reply and its answer log, without the answer or a grade, and gives the attempt a trust score between 0 and 1. From each attempt it writes up to three test principles, checks that would separate competing answers, and, if the score is at least 0.45, one method principle, a reusable analysis strategy. Because the reflection LLM reads the agent's reply, a principle could be tied to one problem; an entry gate rejects such principles, for example those that name the question, an accession or a data file or restate the agent's own answer, and allows one rewrite. A hold audit then asks an LLM whether each principle is a check or a decision rule. A decision rule written from an attempt that scored below 0.75 is pruned, that is, kept in the store but not given to other questions, because a wrong check costs a few tool calls whereas a wrong decision rule can override the agent's own evidence. In the mixed-stream experiment of Figure~\ref{fig:transfer}e--g, the store is also pruned after every iteration: near-duplicate principles are merged, principles never found relevant are retired, and the store is capped at 2,000 principles.

\subsection{Evolve: principle abstraction and governance}
\label{sec:evolve}

Reliable evidence is distilled into principles that state when an analytical strategy should be used, how an intermediate result should be checked or which failure mode should be avoided, and each principle keeps links to its source evidence and tasks. Two further steps keep the principle store useful over iterations (step 6 in Figure~\ref{fig:method}). A generalisation gate holds out a fifth of the questions and returns the store to its best earlier version when performance on them keeps falling; performance is measured as accuracy where labels are revealed online, and as the mean score of the label-free judge otherwise. Principles that repeatedly fail after being used are revised by an LLM, which keeps their useful core and rewrites the rest, at most five per iteration. These two steps were used on BixBench-50 and the single-call benchmarks; on the other benchmarks the optional write mechanisms take their place.

\subsection{Read: retrieving evidence and principles}
\label{sec:read}

At read time the agent receives two kinds of context under a fixed budget: evidence from earlier attempts on the same task, in descending trust, and principles from the whole store. By default, principles are ranked by domain, lexical relevance and trust. Principles from the current task are excluded whenever cross-task transfer is evaluated.

\paragraph{Optional read mechanisms$^{\dagger}$.} When the store grows to thousands of principles, an LLM selector can replace ranking: in one call per question it rates each candidate principle from 0 to 10 for that question and a description of its data, and keeps those rated at least 5, at most one per source question, within a budget of about 800 tokens. A question ledger gives the agent a short, label-free summary of what earlier attempts on the same question found. It omits vote counts and marks findings that came only from attempts that had themselves read the ledger, so that the ledger does not reinforce its own conclusions.

\subsection{Label-free memory-store gating}
\label{sec:adoption}

With one attempt per question per iteration, a single attempt can change a correct answer by chance. \namens{} therefore keeps, for each question, a stored answer chosen without labels (answer adoption), as an optional mechanism$^{\dagger}$. Every attempt votes for its answer with weight $0.8^{k}$, where $k$ is the number of iterations since the attempt, and the stored answer changes only when another answer leads it by at least 0.5 votes. For expensive runs, an optional scheduler can stop re-running a question whose recent answers are identical, while still re-running a random 10\% of such questions in every iteration, and a question that is not re-run keeps its stored answer.

\subsection{Evaluation framework}
\label{sec:evaluation}

\begin{figure*}[htp]
  \centering
  \includegraphics[width=0.98\textwidth]{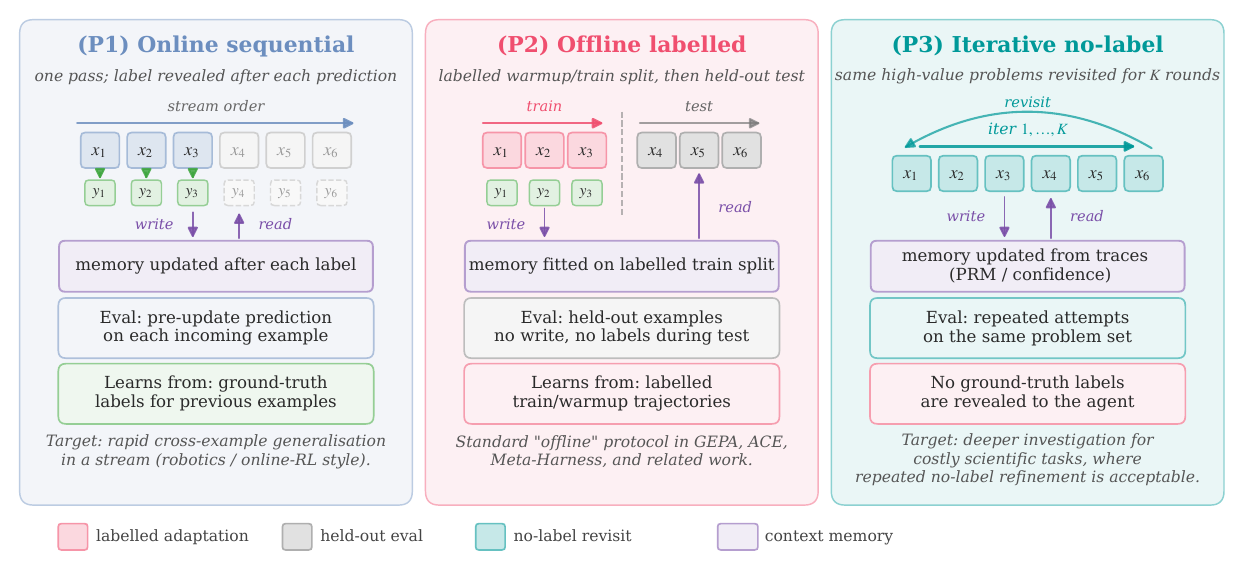}
  \caption{\textbf{Three evaluation protocols.}
  \textbf{P1} (\textcolor[HTML]{6C8EBF}{slate blue})\,:\,online learning with labels: each example is answered once, and its label is then revealed and can inform later examples.
  \textbf{P2} (\textcolor[HTML]{F04F6F}{coral})\,:\,offline learning with labels, as in related prompt- and context-optimisation work: memory is built on a labelled training split and frozen before evaluation on held-out examples.
  \textbf{P3} (\textcolor[HTML]{009999}{teal})\,:\,label-free self-improvement: the same problems are revisited over rounds, and the memory is updated from the agent's own attempts without any correct-answer label.
  P3 is the main setting of this work, and P2 appears only through its frozen evaluation, which all transfer experiments use. Table~\ref{tab:exp_design} gives the protocol of each benchmark.}
  \label{fig:exp_design}
\end{figure*}

\paragraph{Evaluation protocols.}
We use three protocols depending on whether correct-answer labels are available. \textit{P1, online sequential learning}: an example is evaluated before its label becomes available for subsequent examples. \textit{P2, offline labelled generalisation}: a store is constructed on a labelled training split and frozen before held-out evaluation. \textit{P3, iterative label-free self-improvement}: the same difficult tasks may be revisited across iterations, but no correct-answer label is ever provided to the memory-update loop. P3 is the primary scientific setting in this work. P2 is used only in its frozen form: every transfer experiment freezes a memory learned under P1 or P3 and evaluates it, without further learning, on held-out tasks, other harness--models or other benchmarks. Supplementary Figure~\ref{fig:exp_design} and Table~\ref{tab:exp_design} map the protocols to benchmarks.

\paragraph{Benchmarks.}
BioMysteryBench v11~\cite{anthropic_bmb} contains 90 open-ended bioinformatics problems with real data and no answer options, 17 of which form a hard subset. Free-text answers are graded against a rubric by an LLM judge. AzBioBench is an internal benchmark of 30 problems that has never been released: 8 in genomics, 7 in bulk RNA-seq, 7 in single-cell RNA-seq and one each in proteomics, spatial proteomics, epigenomics, mutational signatures, multi-omics, survival analysis, drug-combination screening and antibody sequencing. Five are variants with corrupted inputs, in which the agent must notice the error. LAB-Bench~2 SeqQA2~\cite{laurent2026labbench2} contributes 400 sequence-analysis questions, and BixBench-50~\cite{bixbench2025} 50 verified multiple-choice questions, each answered by analysing its experimental data. The single-call benchmarks are S2D~\cite{barman_symptom2disease_2023}, USPTO-50k~\cite{lowe2012extraction} and a 513-question text-only subset of HLE~\cite{phan2025hle}. The Crohn's disease tasks are described in Supplementary Section~\ref{app:ibd_validation_details}.

\paragraph{Agents and models.}
On BioMysteryBench, agents ran in three harnesses, Claude Code~\cite{anthropic_claudecode}, Terminus~2~\cite{merrill2026terminalbench} and K-Dense~\cite{brueckner2026k}, with Claude Opus~5.5, Claude Sonnet~5.5, GPT-6 Sol, DeepSeek V4 Flash and DeepSeek V4.1 Flash~\cite{xu2026deepseek}. The reflection LLM was Claude Opus~5.5 in every combination. The other benchmarks used Qwen3.6-35B-A3B served locally, both as the agent (Biomni~\cite{biomni2025} for LAB-Bench~2, BixBench-50 and the Crohn's disease tasks, Terminus~2 for AzBioBench and a single call for S2D, USPTO-50k and HLE) and for every memory-side call. Which optional mechanisms were used on each benchmark is listed in Supplementary Table~\ref{tab:exp_design}.

\paragraph{Baselines.}
Each benchmark compares \namens{} with the same agent without memory and, in Figure~\ref{fig:ml_results}a, with ACE~\cite{ace2025} and ReasoningBank~\cite{ouyang2026reasoningbank}. In the label-free protocol neither baseline receives labels: ACE updates its playbook from proxy feedback, and ReasoningBank judges its own attempts and retrieves the memory items of the most similar earlier question.

\paragraph{Memory transfer.}
To test transfer between harness--models (Figure~\ref{fig:ml_results}c), the memory of each source was frozen at the last iteration in which a stored answer changed, and each question of the target was run once, without learning, with up to four principles selected for it from that memory and, where the source had one, the source's ledger for that question. To test transfer between data splits (Figure~\ref{fig:ml_results}d), BixBench-50, AzBioBench, S2D, USPTO-50k and HLE were pooled and shuffled within each benchmark into five splits of the same composition. A memory learned on one split, under each benchmark's own protocol, was frozen and evaluated on the others, and the change is averaged over the five benchmarks. In both cases the change is measured against the same agent without memory on the same questions. Further details are given in Supplementary Sections~\ref{app:bmb_v11} and~\ref{app:mixed}, and transfer between benchmarks is described in Supplementary Section~\ref{app:cross_benchmark}.

\paragraph{Statistics.}
An iteration, shown as an improvement round in the figures, is one pass of the agent over the questions, and each question is attempted at most once per iteration and arm. Error bars are 95\% bootstrap intervals over questions.

\clearpage
\section*{Supplementary Information}
\label{sec:supplementary}

\renewcommand{\thesubsection}{S\arabic{subsection}}
\renewcommand{\theHsubsection}{supp.\arabic{subsection}}
\setcounter{subsection}{0}

\definecolor{tocsupp}{HTML}{000000}
\begingroup
\hypersetup{linkcolor=tocsupp,citecolor=tocsupp}
\startcontents[sections]
\printcontents[sections]{l}{1}{\setcounter{tocdepth}{2}}
\endgroup
\clearpage

\subsection{Case studies}
\label{app:case_studies}

\begin{figure*}[htp]
  \centering
  \includegraphics[width=\textwidth]{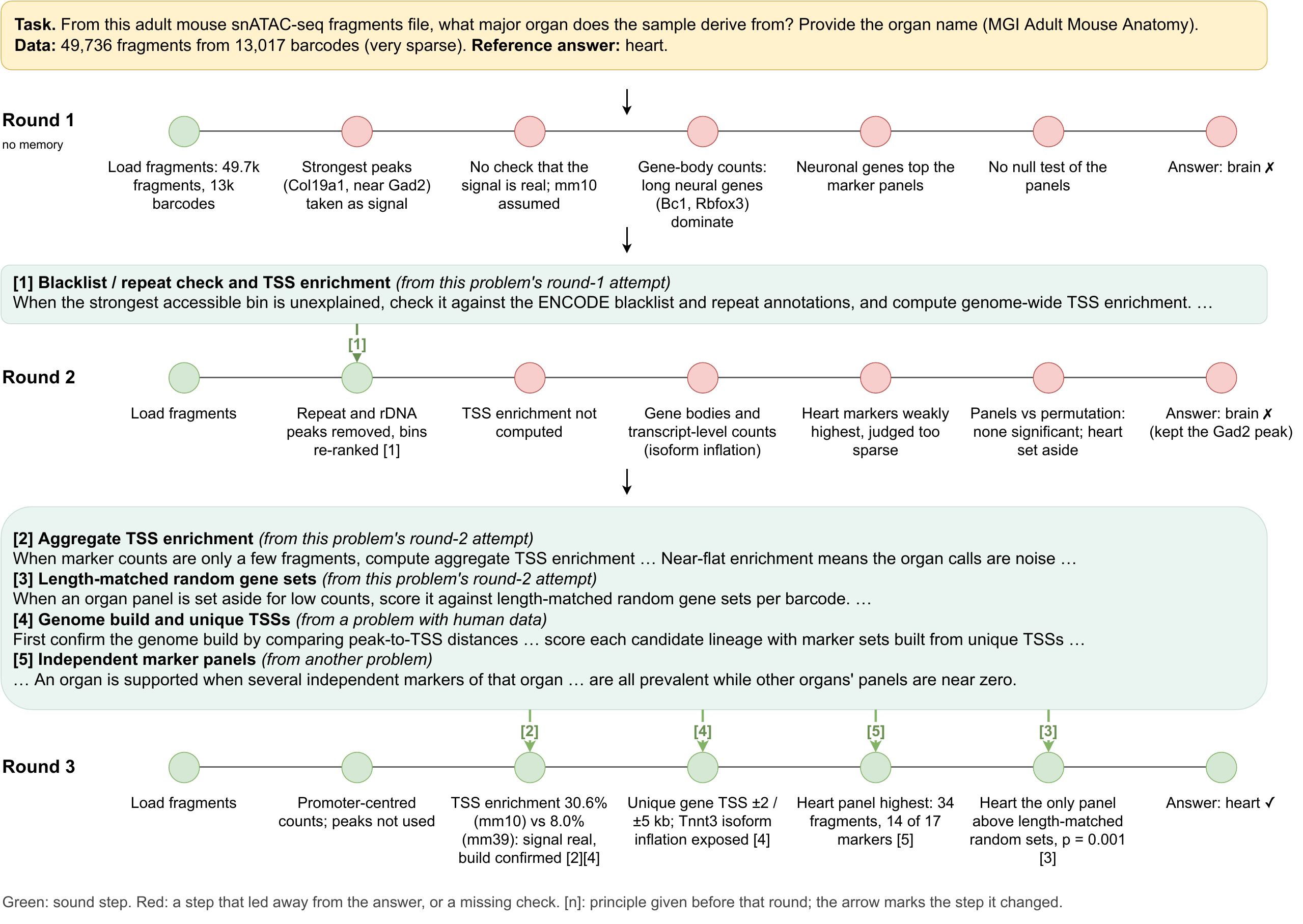}
  \caption{\textbf{Principles from earlier attempts lead the agent to the correct organ (Terminus~2 with DeepSeek V4.1 Flash).}
  The agent must tell which mouse organ a sparse single-nucleus ATAC-seq sample comes from. Without memory it answers brain (round 1). A principle from that attempt makes it remove artefact peaks in round 2, but the answer stays brain. In round 3, principles from its round-2 attempt and from two other problems make it check that the signal is real and compare each organ's marker genes with random gene sets. Only the heart markers stand out, and the agent answers heart, the reference answer, and keeps this answer in later rounds.}
  \label{fig:case_hb026}
\end{figure*}

\begin{figure*}[htp]
  \centering
  \includegraphics[width=\textwidth]{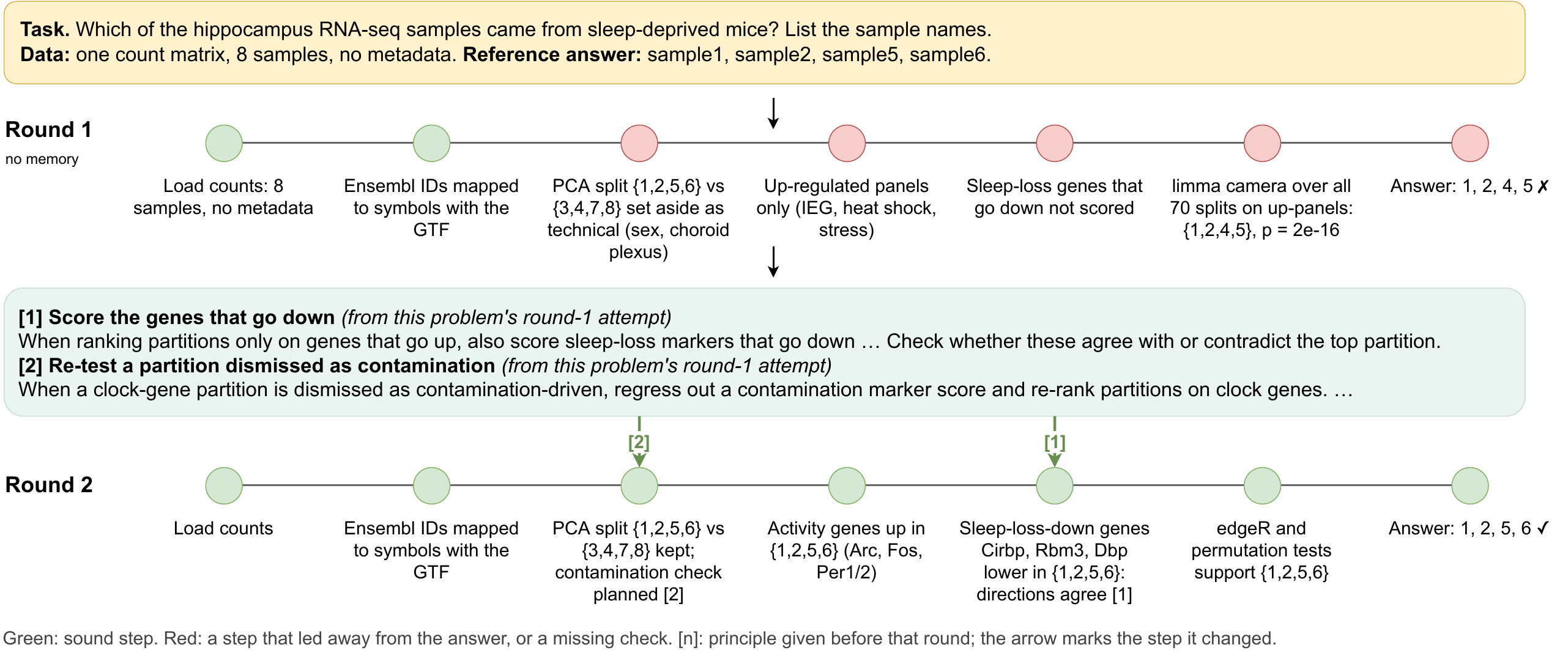}
  \caption{\textbf{A principle from a failed attempt identifies the sleep-deprived samples (Terminus~2 with DeepSeek V4.1 Flash).}
  The agent must tell which of eight mouse hippocampus RNA-seq samples come from sleep-deprived animals, without metadata. In round 1 it scores only genes that rise with sleep loss and picks the wrong samples. A principle written from that attempt asks it to also score genes that fall with sleep loss. In round 2 both kinds of gene point to samples 1, 2, 5 and 6, the reference answer, which the agent keeps in later rounds.}
  \label{fig:case_hb029}
\end{figure*}

\begin{figure*}[htp]
  \centering
  \includegraphics[width=\textwidth]{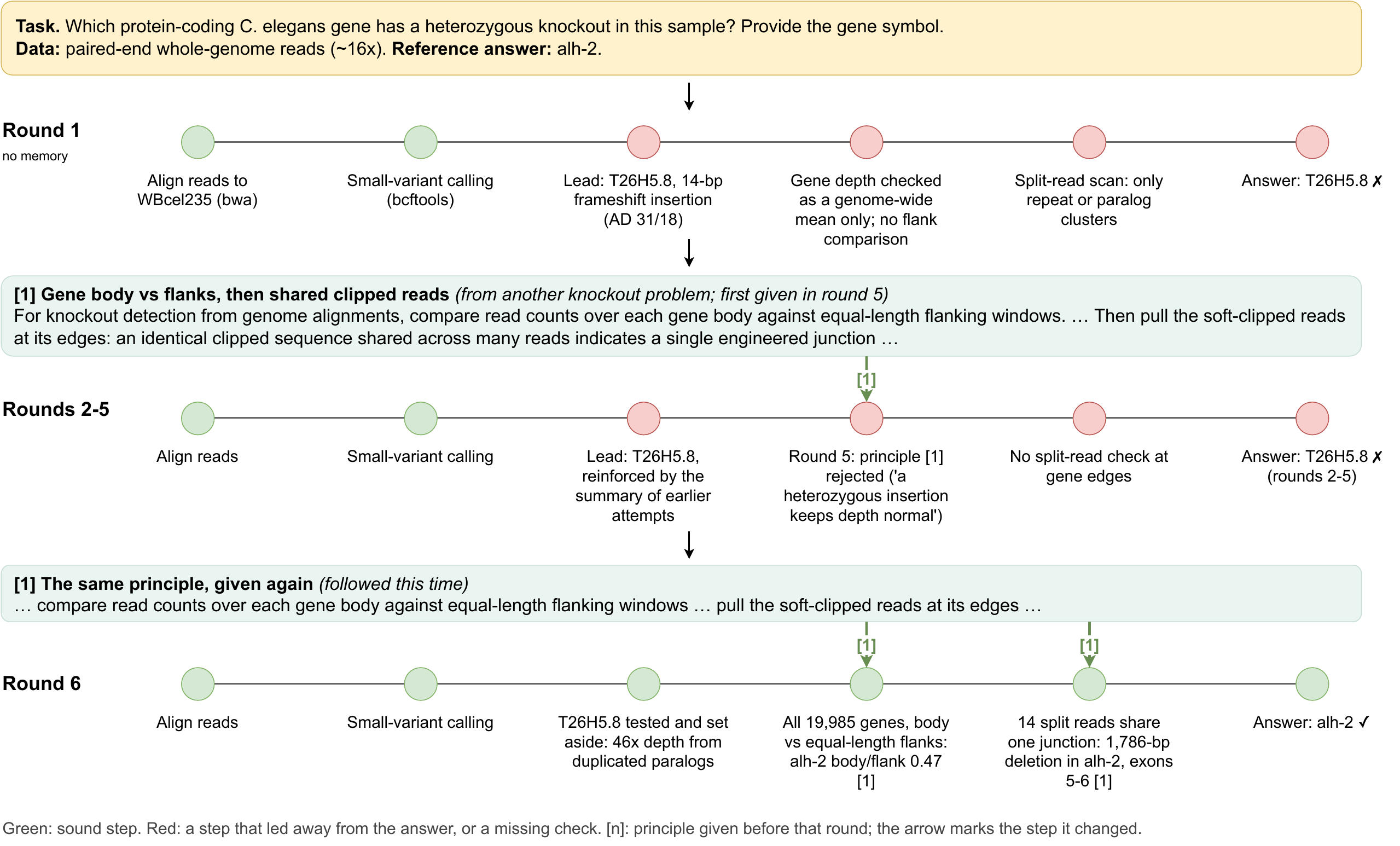}
  \caption{\textbf{A principle from another problem finds the gene deletion (Terminus~2 with Gemini~3.8 Flash).}
  The agent must find which \textit{C. elegans} gene carries a heterozygous knockout, from whole-genome reads. For five rounds it reports a small insertion in \textit{T26H5.8}. A principle written on another knockout problem asks it to compare each gene's read depth with that of the flanking regions and to look for reads that split at the same point. The agent rejects this principle in round 5 and follows it in round 6, when it finds a deletion in \textit{alh-2} and gives the reference answer.}
  \label{fig:case_recffr}
\end{figure*}

Supplementary Figures~\ref{fig:case_hb026}--\ref{fig:case_recffr} follow three
BioMysteryBench v11 problems on which the agent changed a wrong answer to the
correct one after it was given principles written from earlier attempts. We
selected problems that were wrong in one round, correct in the next after given at least one
principle that \textit{the reflection LLM rated as followed and helpful}
(Supplementary Section~\ref{app:optional_mechanisms}). All three cases use Terminus~2, which records the full
trajectories. 

In each figure a row is one round of the agent attempt steps on one problem. Circles are
the main steps of the attempt: green for a sound step, red for a step that led
away from the reference answer or a missing check. Boxes hold the principles the
agent was given before that round, and arrows mark the step each one changed.
The principles were written without labels by the reflection LLM. The effect of a principle, marked by an arrow, is the reflection LLM's rating after the attempt.

\subsection{Extended methods and evaluation protocols}
\label{app:extended_methods}

This section describes the evaluation protocols, the configuration used on each
benchmark, one \namens{} iteration, the optional mechanisms, and what each
component of \namens{} sees.

\subsubsection{Three evaluation protocols}
\label{app:exp_design}

The three protocols differ in when, if ever, correct answers become available,
which is how applications mainly differ. In scientific discovery the answer to an
open problem is unknown while the work is done, so the agent must improve from its
own attempts on the same problems, without labels (P3); this setting is closest to
research and is the main one in this work. Where many short questions arrive and
each answer is checked soon after, as in diagnosis from symptoms or reaction
prediction, labels arrive one at a time (P1). Where a labelled collection exists in
advance, memory can be built on it and then frozen (P2), the usual setting of
prompt- and context-optimisation work. P2 is not a main protocol here, but its
frozen evaluation underlies all transfer experiments: a memory learned under P1 or
P3 is frozen and then used, without further learning, by other harness--models
(Figure~\ref{fig:ml_results}c), on other data splits (Figure~\ref{fig:ml_results}d)
and benchmarks (Figure~\ref{fig:cross_benchmark_transfer}), and on new Crohn's
disease tasks (Supplementary Section~\ref{app:ibd_validation_details}).

\begin{table*}[htp]
\centering
\footnotesize
\setlength{\tabcolsep}{3.5pt}
\renewcommand{\arraystretch}{1.18}
\definecolor{tabBio}{HTML}{005B67}
\definecolor{tabText}{HTML}{1F5B8F}
\definecolor{tabBioBg}{HTML}{ECF8F4}
\definecolor{tabTextBg}{HTML}{EBF4FD}
\definecolor{tabP1}{HTML}{6C8EBF}
\definecolor{tabP3}{HTML}{009999}
\caption{\textbf{Benchmarks, agents and \namens{} configurations.} \textit{Protocol}: \textcolor{tabP3}{P3}, label-free; \textcolor{tabP1}{P1}, each label revealed after the answer; P2, a frozen memory evaluated on held-out tasks, is used only in the transfer experiments (Figure~\ref{fig:exp_design}). \textit{Rounds}: improvement rounds before the result. \textit{Mechanisms}: those used in addition to the core loop of Figure~\ref{fig:method}. \textit{Result}: \namens{} accuracy, with the change against the same agent without memory in brackets (for BioMysteryBench v11, against the Vals.ai leaderboard).}
\label{tab:exp_design}
\begin{tabularx}{\textwidth}{@{}>{\raggedright\arraybackslash}p{2.9cm} r >{\raggedright\arraybackslash}p{3.0cm} c r >{\raggedright\arraybackslash}X r@{}}
\toprule
\textbf{Benchmark} & \textbf{\#Q} & \textbf{Agent} & \textbf{Protocol} & \textbf{Rounds} & \textbf{Mechanisms beyond the core loop} & \textbf{Result} \\
\midrule
\multicolumn{7}{@{}l}{\textcolor{tabBio}{\textbf{Agentic biology}}} \\
\rowcolor{tabBioBg} BioMysteryBench v11 & 90 & Claude Code, Claude Opus~5.5 & \textcolor{tabP3}{\textbf{P3}} & 24 & trust score, entry gate, hold audit, LLM selector, question ledger, answer adoption & 85.6\% (+6.3) \\
\rowcolor{tabBioBg} BioMysteryBench v11 & 90 & Terminus~2, DeepSeek V4.1 Flash & \textcolor{tabP3}{\textbf{P3}} & 24 & as above & 76.7\% (+8.9) \\
\rowcolor{tabBioBg} BioMysteryBench v11, hard subset & 17 & six harness--models & \textcolor{tabP3}{\textbf{P3}} & 9 & as above & +5.9 to +17.6 \\
\rowcolor{tabBioBg} AzBioBench & 30 & Terminus~2, Qwen3.6-35B-A3B & \textcolor{tabP3}{\textbf{P3}} & 10 & trust score, entry gate, hold audit, LLM selector, seed checks, answer adoption & 61.6\% (+12.1) \\
\rowcolor{tabBioBg} LAB-Bench~2 SeqQA2 & 400 & Biomni, Qwen3.6-35B-A3B & \textcolor{tabP3}{\textbf{P3}} & 6 & trust score, entry gate, question ledger, convention notes & 65.8\% (+6.6) \\
\rowcolor{tabBioBg} BixBench-50 & 50 & Biomni, Qwen3.6-35B-A3B & \textcolor{tabP3}{\textbf{P3}} & 12 & generalisation gate, principle revision, answer adoption & 89.6\% (+14.6) \\
\midrule
\multicolumn{7}{@{}l}{\textcolor{tabText}{\textbf{Single call}}} \\
\rowcolor{tabTextBg} S2D & 1{,}200 & single call, Qwen3.6-35B-A3B & \textcolor{tabP1}{\textbf{P1}} & 10 & generalisation gate, principle revision, de-duplication, answer adoption & 98.7\% (+41.5) \\
\rowcolor{tabTextBg} USPTO-50k & 1{,}000 & single call, Qwen3.6-35B-A3B & \textcolor{tabP1}{\textbf{P1}} & 10 & as for S2D & 69.4\% (+25.3) \\
\rowcolor{tabTextBg} HLE (text-only) & 513 & single call, Qwen3.6-35B-A3B & \textcolor{tabP1}{\textbf{P1}} & 10 & generalisation gate, principle revision, answer adoption & 13.3\% (+3.9) \\
\midrule
\rowcolor{tabBioBg} LAB-Bench~2 SeqQA2, BixBench-50, S2D, USPTO-50k, HLE & 458 & Biomni, Qwen3.6-35B-A3B & \textcolor{tabP3}{\textbf{P3}} & 30 & trust score, entry gate, hold audit, LLM selector, question ledger, convention notes, pruning, answer adoption & 62.7\% (+7.6) \\
\bottomrule
\end{tabularx}
\end{table*}

\subsubsection{One \namens{} iteration}
\label{app:dime_iteration}

Algorithm~\ref{alg:dime_iteration} shows one pass over all questions, as run on
BixBench-50. Its last two steps act on the whole principle store: a
\textit{generalisation gate} rolls the store back to its best earlier version when
the score on held-out questions keeps falling, and \textit{principle revision}
rewrites principles that keep failing instead of deleting them. The single-call
benchmarks use the same steps, with each label revealed after the answer. The other
benchmarks control the memory per attempt, principle and question instead, with the
optional mechanisms below (Table~\ref{tab:exp_design}).

\begin{algorithm}[htp]
\caption{One \namens{} iteration (single pass over all questions, label-free)}
\label{alg:dime_iteration}
\begin{algorithmic}[1]
\STATE \textbf{Input}: question set $\mathcal{Q}$, principle store $\mathcal{P}$, evidence store $\mathcal{S}$, best accepted snapshot $\mathcal{P}^*$
\STATE \textbf{Parameters}: gate fraction $\rho=0.2$, patience $p=3$, revision threshold $\theta_{\text{hurt}}=0.3$
\FOR{each question $q \in \mathcal{Q}$}
    \STATE \textbf{Read}: per-question evidence in descending trust order $+$ top-$k$ principles by domain and lexical relevance
    \STATE \textbf{Act}: fixed agent produces attempt $\xi_q$
    \STATE \textbf{Decompose}: $\xi_q \to \{i_1,\ldots,i_n\}$ typed Tool / Reason / Answer items
    \STATE \textbf{Score}: an LLM reviews each $i_k$ without the answer $\to r_k \in \{+1,0,-1\}$
    \STATE \textbf{Update trust}: apply Eq.~\ref{eq:trust_update} per item
    \STATE \textbf{Forget}: remove items with $\tau_k<0.1$; keep items with $0.1\leq\tau_k<0.3$ but do not retrieve them
    \STATE \textbf{Abstract}: distil items with $\tau_k\geq0.3$ into candidate principles
    \IF{$q$ is in the gate subset $\mathcal{G}$}
        \STATE Update principle helpful / harmful counts from the label-free judge
    \ENDIF
\ENDFOR
\STATE \textbf{Generalisation gate}: $s^{(t)} \leftarrow$ mean score of the label-free judge over $\mathcal{G}$
\IF{$s^{(t)} \geq s^*$}
    \STATE Accept: $\mathcal{P}^* \leftarrow \mathcal{P}$; reset patience
\ELSE
    \STATE Decrement patience; if patience reaches $0$, roll back $\mathcal{P} \leftarrow \mathcal{P}^*$
\ENDIF
\STATE \textbf{Principle revision}: for each $p$ with hurt rate $>\theta_{\text{hurt}}$ and usage $\geq2$, ask an LLM to preserve the useful core and revise the harmful part (at most five candidates per iteration)
\end{algorithmic}
\end{algorithm}

\paragraph{Evidence and principles.}
Evidence belongs to one question, so an agent that revisits a problem can read its
own earlier work. Principles are shared by all questions, so they can transfer
between them. Principle feedback and the gate use only the gate subset $\mathcal{G}$,
a fifth of the questions. On S2D and USPTO-50k, which are revisited over 10 rounds,
each question keeps a single entry in memory that is refreshed every round
(de-duplication in Table~\ref{tab:exp_design}), so that copies of the same question
do not crowd out other evidence.

\subsubsection{Optional mechanisms in detail}
\label{app:optional_mechanisms}

Methods marks with $\dagger$ the optional mechanisms that \namens{} adds for long,
open-ended problems. They follow one design principle. On such problems an attempt
is long and costly, each problem is attempted once per round, and a wrong principle
can override the agent's own evidence, so \namens{} controls risk at the level of
each attempt, principle and question rather than by rolling back the whole store.
This section adds the details needed to reproduce them, in the order of Methods;
Table~\ref{tab:exp_design} lists where each was used.

\paragraph{Reflection LLM.} Long, open-ended problems produce attempts that are
optionally judged as a whole. A reflection LLM then takes the place of the
item-by-item review of the core loop (steps 2 and 3 in Figure~\ref{fig:method}): it
reads the question, the agent's final reply and its log, without the answer, scores
the whole attempt from 0 to 1, and writes principles from it directly, each
carrying the attempt's score. It writes up to three test principles from every
attempt, because a check can be useful whatever the outcome, but a method principle
only from an attempt scoring at least 0.45, because a reusable strategy should come
from an attempt that looks sound. It also rates whether the agent followed each
principle it was given and whether that helped; \namens{} records these ratings but
does not use them.

\paragraph{Convention notes.} Some task families share conventions that have
nothing to do with the science, such as the function to call or the expected output
format, and getting them wrong can make a sound analysis fail. On LAB-Bench~2 and in
the mixed stream, the reflection LLM therefore also writes short notes on such
conventions, from attempts it scores highly.

\paragraph{Entry gate.} The reflection LLM reads the agent's final reply, so a
principle could restate the agent's own answer to that question or name the
question or its data files. Such a principle describes one problem rather than a
method, so the entry gate of Methods rejects it and lets the reflection LLM rewrite
it once.

\paragraph{Hold audit.} The hold audit of Methods reads only the principle text, not
the score of its attempt. It is repeated whenever the memory is rebuilt, so a
principle can move between stored and pruned.

\paragraph{Selector.} The default ranking by domain, lexical relevance and trust
cannot tell apart thousands of principles from the same domain, so on large stores
the LLM selector of Methods takes its place. It sees the question and a short
description of its data, but no answer. It keeps at most one principle per source
question, so that no single question dominates what the agent reads, and always adds
the question's own most recent test principles, so that checks written on a problem
are tried on its next attempt.

\paragraph{Question ledger.} A summary of earlier attempts can lock a question onto
a wrong answer by repeating its own conclusions. Besides the rules given in Methods,
a second model therefore checks each summary. In the Claude Opus~5.5 run, a question
whose answers kept changing, or whose attempts reported a conflict between its
wording and its data, was also run without memory or had its ledger rebuilt from its
attempt without memory (5 of the 90 questions).

\paragraph{Scheduler.} The scheduler of Methods treats a question as settled when its
last five answers agree.

\subsubsection{What each component sees}
\label{app:label_audit}

Table~\ref{tab:label_audit} shows which signal each component sees in the
label-free runs (P3). In the P1 runs, each label is revealed after the answer and
can be used by every component.
On BioMysteryBench the reflection LLM is Claude Opus~5.5 for every harness--model;
elsewhere every memory-side call uses the agent's own model. Like the agent, the
reflection LLM can be confidently wrong, and its score is too coarse to tell when
to stop learning (\S\ref{app:population_validation}).

\subsection{BioMysteryBench v11 runs}
\label{app:bmb_v11}

BioMysteryBench v11 has 90 problems, each with real data and a free-text answer;
17 of them form a hard subset. An LLM judge grades each final answer against the
problem's rubric. In each round every problem is attempted at most once, and the
first round runs without memory. Claude Code with Claude Opus~5.5 and Terminus~2
with DeepSeek V4.1 Flash each ran 24 rounds on all 90 problems, and the six
harness--models of Figure~\ref{fig:ml_results}b each ran 9 rounds on the hard
subset, each with its own memory. The reflection LLM, hold audit,
selector and ledger never see the rubric or a grade.

\begin{table}[htbp]
\centering
\small
\setlength{\tabcolsep}{4pt}
\renewcommand{\arraystretch}{1.2}
\caption{\textbf{What each component sees in the label-free runs.} $\dagger$, optional (Methods). Only the grader compares answers with the reference, and its grades are used for scoring.}
\label{tab:label_audit}
\begin{tabularx}{\textwidth}{@{}l >{\raggedright\arraybackslash}X c c >{\raggedright\arraybackslash}p{3.2cm}@{}}
\toprule
\textbf{Component} & \textbf{Reads} & \textbf{Answer or rubric} & \textbf{Grades} & \textbf{Changes the memory} \\
\midrule
Agent & task, data, given principles and ledger & \ding{55} & \ding{55} & no \\
LLM review of evidence items & the items of one attempt & \ding{55} & \ding{55} & trust of items \\
Reflection LLM$^{\dagger}$ & question, final reply, answer log & \ding{55} & \ding{55} & trust score, principles \\
Entry gate$^{\dagger}$ & new principle, question, data-file names, the agent's answer & rubric$^{a}$ & \ding{55} & blocks principles \\
Hold audit$^{\dagger}$ & principle text & \ding{55} & \ding{55} & prunes principles \\
Selector$^{\dagger}$ & question, description of its data, candidate principles & \ding{55} & \ding{55} & no \\
Question ledger$^{\dagger}$ & earlier attempts on the question & \ding{55} & \ding{55} & writes summaries \\
Answer adoption$^{\dagger}$ & the agent's earlier answers & \ding{55} & \ding{55} & stored answers \\
Generalisation gate & mean score of the label-free judge on held-out questions & \ding{55} & \ding{55} & restores an earlier memory \\
Principle revision & principle and its use counts from the label-free judge & \ding{55} & \ding{55} & rewrites principles \\
\midrule
\textbf{Grader} & \textbf{final answer, reference answer or rubric} & \textbf{\ding{51}} & \textbf{\ding{51}} & \textbf{no} \\
\bottomrule
\end{tabularx}

\smallskip
{\footnotesize
$^{a}$On BioMysteryBench only, a code check also rejects principles that share a word with the grading rubric, which could enter only through the agent's own reply; the check can only remove principles, and the reflection LLM never sees the rubric.
On AzBioBench the memory also starts from eight quality-control checks written by hand from the agent's failures without memory (seed checks in Table~\ref{tab:exp_design}).}
\end{table}

In the Claude Code run the agent's own model writes the principles, so the agent
improves from its own feedback. In the Terminus~2 run a stronger model writes them,
which gives the agent feedback from outside, still without labels.
For the transfer matrix of Figure~\ref{fig:ml_results}c, each harness--model's
memory was frozen, and each target answered once with
up to four principles.
Supplementary Section~\ref{app:principle_taxonomy} describes what the Claude
Opus~5.5 memory contains.

\subsection{Mixed stream, mixed splits and transfer between benchmarks}
\label{app:mixed}

\subsubsection{Mixed stream: \namens{} with and without curation}
\label{app:mixed_stream}

The mixed stream (Figure~\ref{fig:transfer}e--g) asks what \namens{}'s curation
adds to the lessons it distils. In every round, the same agent, Biomni with
Qwen3.6-35B-A3B, attempts the same 458 tasks from five benchmarks
(Table~\ref{tab:mixed_stream}), and no correct answer reaches any memory. The first
round runs without memory (55.1\% correct). Of the tasks, 91 never enter a memory
and show whether the memory helps on tasks it has not seen. Every memory-side call
uses the agent's own model, and each memory was run once.

\namens{} curates the lessons it distils. It scores each attempt for reliability
without the answer and keeps lessons only from reliable attempts (gating), holds
back decision rules from uncertain attempts, selects the few lessons relevant to
each task into its prompt (selection), merges and removes lessons that are
redundant or never relevant and keeps at most 2,000 (forgetting), and keeps for
each task the answer that its repeated attempts best support.

In \textit{\namens{} without curation}, the same learner distils every attempt into
lessons, but every curation step is off:
\begin{itemize}[leftmargin=1.2em,itemsep=1pt,topsep=2pt]
\item nothing is selected: no lesson is scored, filtered, held back or selected;
\item nothing is forgotten: no lesson is ever removed;
\item no answer is kept across rounds: each round's own answers are scored;
\item the lessons go to a folder, one file per attempt, which the agent may read,
because without selection nothing can be placed in the prompt. The agent opened it
in 22--33\% of its attempts per round.
\end{itemize}

Over rounds 4--30, \namens{} without curation stayed at the accuracy without memory
($-0.2$ points) and 8.4 points (95\% CI 6.2--10.7) below \namens{}, whose kept
answers were 63.3\% correct. After 30 rounds its memory held 5.97 million tokens,
27 times \namens{}'s 0.22 million, and it used about a quarter more model tokens per
round.

Table~\ref{tab:mixed_stream} also gives, for rounds 4--12, two further memories.
\textit{Raw transcripts} keeps every finished attempt, right or wrong, as an
unedited file in a folder the agent may read; from round~2 the files exceed its
context window, and the agent opened the folder in about 9\% of its attempts.
\namens{} was 7.0 points (2.8--11.7) above raw transcripts on the 91 unseen tasks.
In \textit{curation with random signals}, \namens{}'s curation runs with its
reliability scores, audit labels, relevance ratings and the agreement among
attempts replaced by random values drawn from \namens{}'s own distributions, so
each round's own answers are scored.

\begin{table}[h]
\centering
\small
\caption{Mixed stream: mean accuracy over rounds 4--12 (\%) with each memory. \namens{} is scored on the answers its memory keeps, the other memories on each round's answers. Last column: difference between \namens{} and \namens{} without curation (95\% bootstrap interval over tasks for the mean).}
\label{tab:mixed_stream}
\setlength{\tabcolsep}{3.5pt}
\begin{tabular}{@{}lrrrrrrr@{}}
\toprule
Benchmark & Tasks & No memory & Raw transcripts & Without curation & Random signals & \namens{} & \namens{} $-$ without curation \\
\midrule
LAB-Bench~2 SeqQA2 & 60 & 51.7 & 51.7 & 48.3 & 53.1 & 61.5 & $+13.2$ \\
BixBench-50 & 50 & 70.0 & 68.7 & 66.0 & 72.4 & 86.4 & $+20.4$ \\
S2D & 150 & 55.7 & 52.7 & 56.5 & 56.7 & 56.6 & $+0.1$ \\
USPTO-50k & 150 & 80.3 & 82.1 & 81.6 & 85.9 & 87.7 & $+6.1$ \\
HLE & 48 & 17.7 & 20.1 & 21.3 & 18.3 & 22.9 & $+1.6$ \\
\midrule
Mean & 458 & 55.1 & 55.1 & 54.8 & 57.3 & 63.0 & $+8.3$ ($+5.8$, $+10.8$) \\
\bottomrule
\end{tabular}
\end{table}

\subsubsection{Mixed splits}
\label{app:mixed_split}

For Figure~\ref{fig:ml_results}d, five benchmarks (BixBench-50, AzBioBench, S2D,
USPTO-50k and HLE) were pooled and split at random into five parts of the same
composition, each with about 240 S2D, 200 USPTO-50k, 103 HLE, 10 BixBench-50 and 6
AzBioBench questions; related questions were kept in the same part. A memory was
learned on each part under each benchmark's own protocol, frozen, and used once on
every other part. Each cell is the change against the same agent without memory,
averaged over the five benchmarks with equal weight.

\subsubsection{Transfer between benchmarks}
\label{app:cross_benchmark}

\begin{figure*}[htbp]
    \centering
    \includegraphics[width=\linewidth]{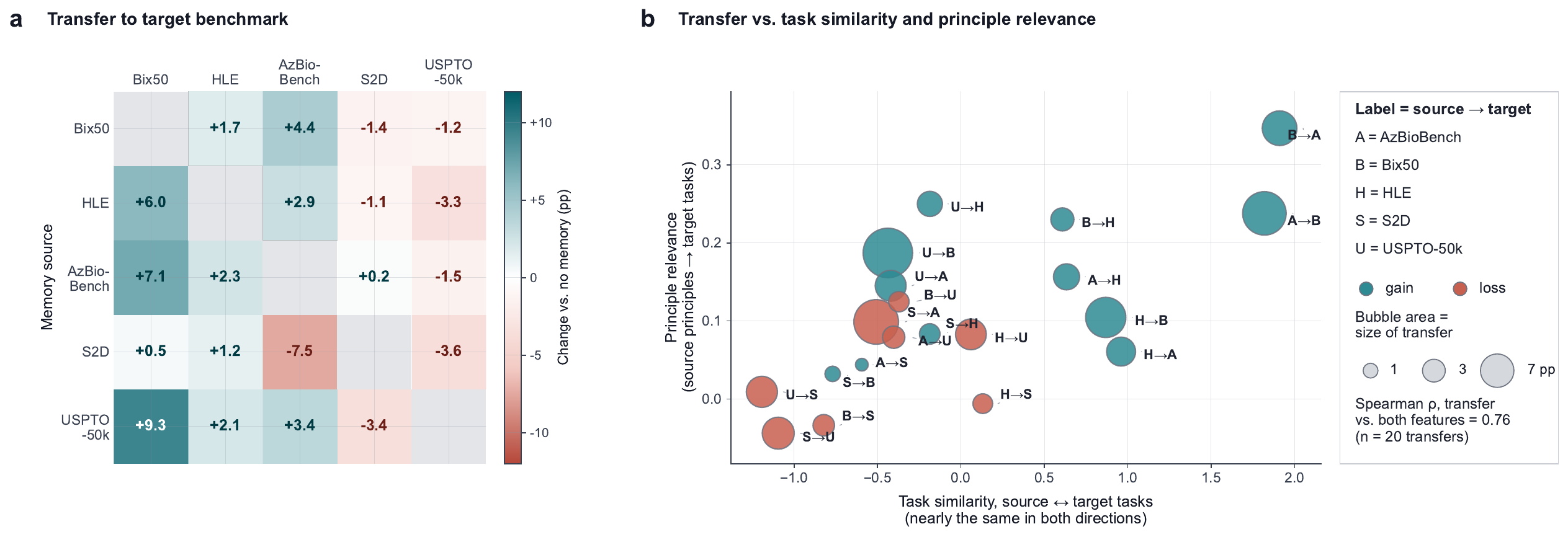}
    \caption{\textbf{Transfer between benchmarks is asymmetric, and task similarity alone explains it only in part.}
    \textbf{(a)}~Change in accuracy on the target benchmark (columns) when the agent is given principles that DiME learned on the source benchmark (rows), relative to the same agent without memory; both axes are ordered by each benchmark's mean change as a target, and the diagonal is not defined. Principles are forced into every task, bypassing DiME's relevance selection, so each cell measures what an unselected memory does on new tasks. Transfer differs by direction: memory from USPTO-50k raises BixBench-50 by 9.3 points, whereas memory from BixBench-50 lowers USPTO-50k by 1.2.
    \textbf{(b)}~The same 20 transfers against task similarity, which is nearly the same in both directions, and principle relevance, the similarity of the source principles to the target tasks, which is not (both defined below). Transfer correlates with task similarity (Spearman 0.63) and more closely with both measures together (0.76; exploratory, 20 pairs): similar tasks do not ensure that the principles fit the target, and the largest gain, from USPTO-50k to BixBench-50, came from dissimilar tasks whose principles fit. Bubble area gives the size of the transfer and colour its sign.}
    \label{fig:cross_benchmark_transfer}
\end{figure*}

Memory learned on one benchmark can also help another. We gave the agent on each of five benchmarks (BixBench-50, AzBioBench, S2D, USPTO-50k and HLE) the principles DiME had learned on a different one, forced into every task, and compared it with the same agent without memory (Figure~\ref{fig:cross_benchmark_transfer}a). Transfer was positive in 12 of the 20 pairs and largest into BixBench-50. It was larger where the source principles were relevant to the target's tasks and the tasks themselves were similar (Figure~\ref{fig:cross_benchmark_transfer}b; Spearman correlation 0.76 with the two measures combined and 0.63 with task similarity alone, in an exploratory analysis of the 20 pairs). Task similarity is nearly the same in both directions, whereas principle relevance is not, and the direction of higher relevance matched the direction of larger transfer in 6 of the 10 benchmark pairs. The two most similar benchmarks, AzBioBench and BixBench-50, transferred in both directions. The memory learned on USPTO-50k raised BixBench-50 accuracy by 9 points although their tasks are dissimilar, and its principles were relevant to BixBench-50's tasks, whereas the memory learned on S2D gave the largest loss, on AzBioBench, whose tasks are dissimilar. The matrix bypasses DiME's relevance selection, so the losses show the cost of principles that do not fit the target's tasks. With selection on, DiME passed none of the S2D or USPTO-50k principles to any of the 30 AzBioBench tasks, so the largest loss does not arise in normal use, and in the mixed stream a memory holding principles from all five benchmarks lowered accuracy on none of them (Table~\ref{tab:mixed_stream}).

\paragraph{How transfer was measured.}
In the transfer matrix (Figure~\ref{fig:cross_benchmark_transfer}), the agent on each target benchmark received a fixed number of principles learned on a source benchmark in every task, bypassing DiME's relevance selection, and its accuracy was compared with that of the same agent without memory. Two quantities describe each source--target pair, both computed from text, with sentence embeddings from all-MiniLM-L6-v2. Task similarity between a source and a target benchmark is $(5\bar{S}+z(K))/6$. Here $\bar{S}$ is the mean $z$-score, over the benchmark pairs, of five symmetric measures on the task text: overlap of subject taxonomies, cosine between embedding centroids of the text and of its topic view, negative maximum mean discrepancy, and cosine between TF-IDF centroids. $K$ is the mean, over target questions, of the highest cosine similarity to any source question, $z$-scored over the 20 directed pairs. Principle relevance is the median, over the principles of the source memory, of the cosine between a principle's embedding and the centroid of the target's task embeddings. The two are combined as the mean of their $z$-scores. Principle relevance was chosen after comparing five candidate measures on the same 20 transfers, so its correlation with transfer is exploratory.

\subsection{What the retained principles encode}
\label{app:principle_taxonomy}

After 24 rounds, the Claude Opus~5.5 memory of Figure~\ref{fig:transfer}a--d holds
2,300 principles (Table~\ref{tab:principle_composition}). Most are test principles,
checks that separate competing answers (1,642); the others are method principles,
reusable analysis strategies (658). The 265 pruned principles come from
lower-scoring attempts and, checked afterwards against the grades, 40\% of them come
from an attempt with a wrong answer, against 22\% of the stored principles. 
A re-run of the entry gate with the reference answers rejected none of the 2,300
principles: none names a question, an accession, a data file or the answer of its
source attempt. The gate is lexical, so it cannot exclude a clause that describes
the outcome of the source problem in other words. Checks and strategies are reused
differently. Of the 3,382 selections in rounds 2--24, 1,860 gave a problem its own
earlier checks, which the selector always adds; of the 1,522 selections from other
problems, 1,087 (71\%) were method principles.
The box shows, verbatim, four method principles that the reflection LLM most often
rated helpful, a test principle used on six questions, and a pruned decision rule.

\begin{table}[h]
\centering
\small
\caption{Principles in the Claude Opus~5.5 memory after round~24, by subject (the colours of Figure~\ref{fig:transfer}a) and kind. Last row: median score of the attempts they were written from.}
\label{tab:principle_composition}
\begin{tabular}{@{}lrrrr@{}}
\toprule
 & \multicolumn{2}{c}{Stored} & \multicolumn{2}{c}{Pruned} \\
\cmidrule(lr){2-3}\cmidrule(l){4-5}
Subject & Method & Test & Method & Test \\
\midrule
Transcriptomics & 160 & 401 & 44 & 49 \\
Genomics and epigenomics & 233 & 626 & 40 & 47 \\
Metagenomics & 116 & 402 & 33 & 34 \\
Other & 27 & 70 & 5 & 13 \\
\midrule
Total & 536 & 1,499 & 122 & 143 \\
Median score of source attempt & 0.80 & 0.70 & 0.60 & 0.55 \\
\bottomrule
\end{tabular}
\end{table}

\begin{tcolorbox}[colback=questbg!50!white, colframe=gray!55, title={\normalsize Principles from the memory of Claude Code with Claude Opus~5.5 (verbatim)}, fonttitle=\bfseries, breakable, left=4pt, right=4pt, label={card:bmb_principle_examples}]
\small\textbf{Method principles.}
\begin{itemize}[leftmargin=1.2em,itemsep=2pt,topsep=2pt]
    \item \textit{Tissue identification from bulk RNA-seq}; given to 11 questions, rated helpful in 36 of 50 ratings$^{\ast}$.
    ``Convert Ensembl gene IDs to symbols using the matching genome annotation release. Then compare normalized expression (TPM) of a panel of tissue-specific markers across all samples, and look at each sample's top-expressed genes to give every sample a tissue label. A credible call needs several independent markers that are strongly enriched in a single sample relative to all the others, not just one high gene.''
    \item \textit{Gene deletion detection from whole-genome sequencing}; 7 questions, 22 of 33$^{\ast}$.
    ``Align all reads to the reference genome and compute per-gene depth normalized to the genome-wide mean. Flag genes with zero coverage across the full ORF, genes with internal gaps, and genes at about half depth, which suggests a heterozygous deletion in a diploid. Confirm each deletion with split-read junction coordinates, and compare those coordinates with known engineered allele boundaries. Assemble the unmapped reads to test for inserted marker cassettes, which separates marker replacements from clean deletions. Check whether a gap's ends sit on flanking repeats such as LTRs, which suggests natural recombination rather than engineering.''
    \item \textit{Cell-line identification from bulk RNA-seq}; 9 questions, 22 of 33.
    ``Map gene IDs to symbols first. Then rank the top-expressed genes and score curated lineage-marker panels for every candidate tissue type, covering hematopoietic subtypes, epithelial, neural, pluripotent and fibroblast. Add sex markers (Y-chromosome genes, XIST) and known line-specific homozygous deletions as genotype-level checks that hold regardless of culture-driven expression changes.''
    \item \textit{Sample-swap detection in RNA-seq}; 6 questions, 12 of 31.
    ``Quantify every sample the same way (a read subsample through a pseudo-aligner such as salmon is enough), then run PCA on the most variable genes. Look for samples whose position on the dominant PC contradicts their metadata label. Confirm with known lineage marker genes. A reciprocal pair, one mislabeled sample in each direction that fits tightly into the other group's sub-cluster, is the signature of a swap rather than degradation or contamination.''
\end{itemize}

\smallskip\textbf{Test principle}, written from an attempt scoring 0.15.
\begin{itemize}[leftmargin=1.2em,itemsep=2pt,topsep=2pt]
    \item \textit{Knockout target identification from bulk RNA-seq}; 6 questions, 6 of 13.
    ``When ranking uses an expression or CPM filter, rerun it without the filter and look for genes near zero in all knockout samples but modestly expressed in controls. Such genes can be true targets that the filter hid.''
\end{itemize}

\smallskip\textbf{Pruned principle}, a decision rule written from an attempt scoring 0.42 whose answer was graded wrong.
\begin{itemize}[leftmargin=1.2em,itemsep=2pt,topsep=2pt]
    \item \textit{Knockout target identification from bulk RNA-seq}.
    ``When several genes are completely silenced in the knockout group, count how many genes go fully off versus fully on at matched control expression levels. If losses clearly outnumber the mirror-image gains, each excess fully lost gene is a likely engineered target, which supports a multi-gene answer. If losses roughly equal gains, the extra losses fit clonal on/off switching around a single target.''
    The rule sets the number of genes in the answer from a count threshold.
\end{itemize}

\smallskip\footnotesize$^{\ast}$Also among the principles given to other harness--models in the transfer experiment of Figure~\ref{fig:ml_results}c.
\end{tcolorbox}

\subsection{Mechanisms that did not raise accuracy}
\label{app:negative}

Several additions tested on BioMysteryBench v11 did not raise accuracy, and turning off single curation steps on the mixed stream changed it little. Unless
stated, the additions are not part of the configurations in Table~\ref{tab:exp_design}.

\begin{itemize}[leftmargin=1.2em,itemsep=3pt,topsep=3pt]
\item \textbf{Competing answers.} Asking Claude Opus~5.5 to test competing answers, or to rebut another model's case for an answer it had rejected, corrected none of its wrong answers (0 of 52 runs), while it kept its correct ones.
\item \textbf{A check before answering.} Asking DeepSeek V4.1 Flash to name the strongest alternative answers and run one check between them mostly confirmed its first answer (4 of 21 runs correct).
\item \textbf{Combining harness--models.} Answering each hard problem by agreement across harness--models (7 of 17 correct), or by sending it to one harness--model chosen by a router trained with grades (8.4 of 17), did not beat Claude Opus~5.5 alone (9 of 17).
\item \textbf{Cleaning the memory by origin.} No rule that removes principles by their origin, such as the question or round they came from, separated principles followed by gains from those followed by losses.
\item \textbf{Uncertainty gating.} Gating what is learned on the reflection LLM's uncertainty, and asking the agent to record open decisions, changed no answer in a 15-problem pilot.
\item \textbf{Selector and ledger.} Neither raised accuracy measurably (selector, 76.7 against 76.0 of 90 correct; ledger, 18 of 26 correct with and without it in a randomised test). The selector is used because thousands of principles cannot all be given, and the ledger because it keeps a question's memory from reinforcing itself.
\item \textbf{Turning off one curation step.} On the mixed stream (\S\ref{app:mixed_stream}), with the rest of the curation in place, accuracy over rounds 4--12 changed little when forgetting was switched off ($-1.3$ points, 95\% CI $-3.1$ to $+0.3$), when the trust gates and the hold audit were switched off ($-0.9$, $-2.5$ to $+0.6$), or when the scores were shuffled across attempts, keeping the share of principles filtered ($-0.5$, $-2.1$ to $+1.0$). Without forgetting the store grew to 14 times the size of \namens{}'s in 19 rounds. Turning off all curation steps together removed the gain (Figure~\ref{fig:transfer}e--g).
\item \textbf{A self-judged vote.} Letting the agent judge which of its competing answers is better supported, as one extra vote in answer adoption, helped DeepSeek V4.1 Flash only in early rounds and did not help Claude Opus~5.5.
\end{itemize}

\subsection{Transfer to unseen Crohn's disease research tasks}
\label{app:ibd_validation_details}

\begin{figure*}[!t]
  \centering
  \includegraphics[width=0.98\textwidth]{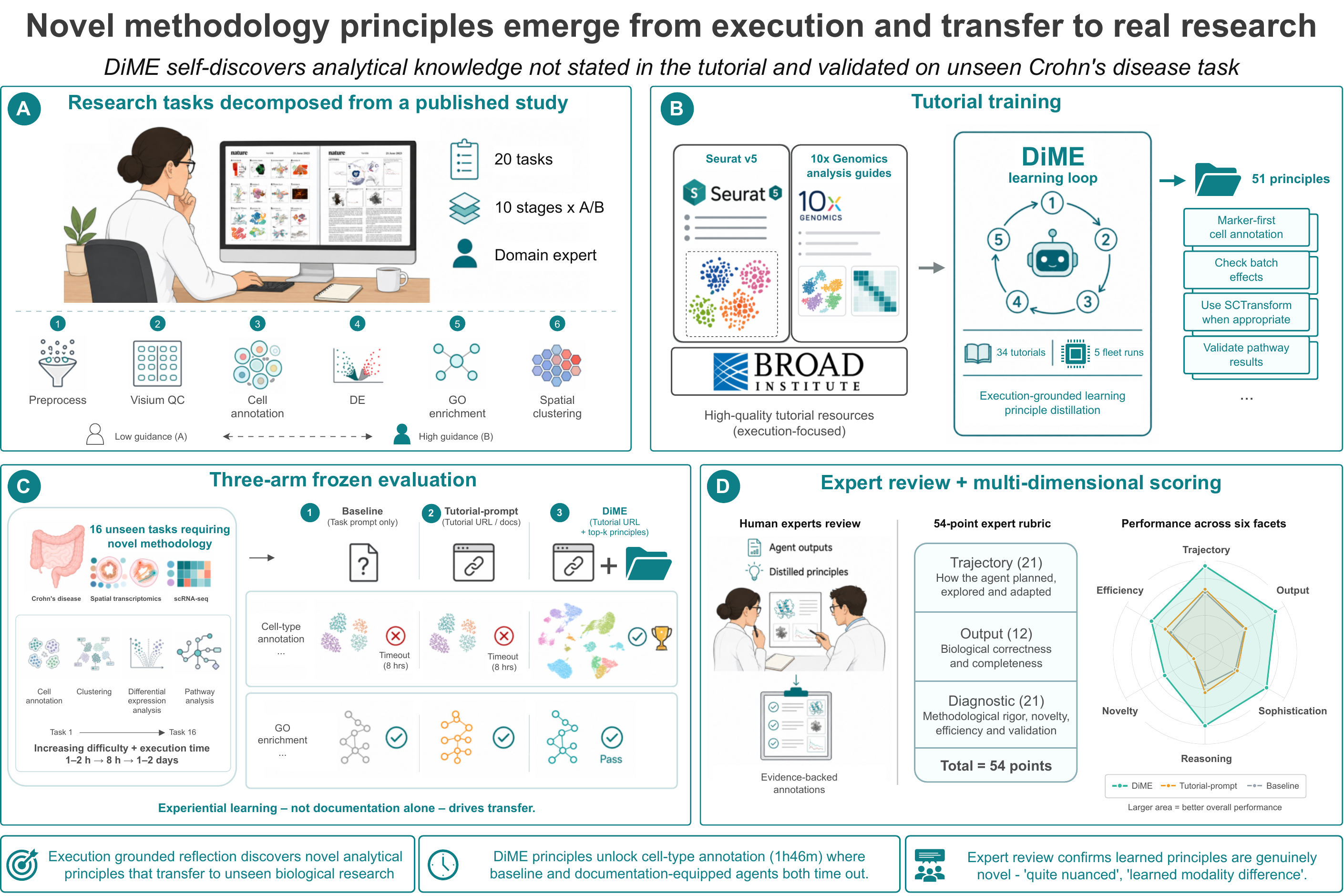}
  \caption{\textbf{Methodology learned from tutorials helps on unseen research tasks designed by an expert.}
  The tasks come from a \textit{Nature} study of Crohn's disease fistulae~\cite{mcgregor2026spatial}.
  \textbf{(a)}~A domain expert designs 20 tasks: 10 analysis stages, each with low and high guidance (Table~\ref{tab:ibd_tasks}).
  \textbf{(b)}~\namens{} learns principles without labels from 34 bioinformatics tutorials (Seurat~v5~\cite{seurat_v5}, 10x Genomics~\cite{10x_guides}, Broad Institute~\cite{broad_scworkshop}), and the 51-principle store of the three-arm comparison is frozen. The 89-principle store of the Xenium annotation (Figure~\ref{fig:sci_annotation}) comes from a second set of tutorials and from \namens{}'s own Xenium attempts (\S\ref{app:tutorial_training}).
  \textbf{(c)}~Three-arm comparison: on the high-guidance annotation task, only the agent with principles finishes.
  \textbf{(d)}~The expert's comments on the learned principles.}
  \label{fig:ibd_forward_transfer}
\end{figure*}

This section gives the details of the Crohn's disease experiments
(Figures~\ref{fig:overview}d1,d2 and~\ref{fig:sci_annotation}). \namens{} first
learned from bioinformatics tutorials on public data unrelated to Crohn's disease,
and the same agent then worked on research tasks that a domain expert designed
independently from a published study. Each store was frozen before it was used, and
no principle was learned from the expert's labels; on the two Xenium annotation
tasks \namens{} also learned from its own attempts, without labels.
Figure~\ref{fig:ibd_forward_transfer} summarises the four stages.

\subsubsection{Source study and data isolation}
\label{app:ibd_source}

The tasks come from a \textit{Nature} study of Crohn's disease fistulae,
``Spatial fibroblast niches define Crohn's fistulae''~\cite{mcgregor2026spatial},
with scRNA-seq (GEO: GSE284230) and Visium spatial transcriptomics
(GEO: GSE283945). Four controls keep the agent from seeing the answers. The
ground-truth cell-type labels used for scoring were generated internally and are
not public. The scored outputs must be computed from the raw data and cannot be
recalled from the paper. The ground truth sits in a folder that no prompt mentions,
and scoring runs separately, after the agent has finished. The raw sequencing reads
were not transferred to the compute cluster, so the two scRNA-seq preprocessing
tasks (1A and 1B) start from the published count matrices and skip read alignment
with CellRanger.

\subsubsection{Tasks}
\label{app:ibd_tasks_design}

A domain expert of the study designed 20 tasks, covering 10 analysis stages at
two levels of guidance (Table~\ref{tab:ibd_tasks}).

\begin{table}[htbp]
\centering
\small
\setlength{\tabcolsep}{4pt}
\renewcommand{\arraystretch}{1.15}
\caption{The 20 Crohn's disease tasks: 10 analysis stages, each with low (A) and high (B) guidance.}
\label{tab:ibd_tasks}
\begin{tabularx}{\textwidth}{@{}l l l X@{}}
\toprule
\textbf{Task} & \textbf{Data} & \textbf{Stage} & \textbf{Guidance} \\
\midrule
1A/1B & scRNA-seq & Preprocessing (CellRanger, merge) & Low / High \\
2A/2B & Visium spatial & Preprocessing, QC and merge & Low / High \\
3A/3B & scRNA-seq & Cell-type annotation & Low / High \\
4A/4B & scRNA-seq & Pseudobulk differential expression & Low / High \\
5A/5B & scRNA-seq & GO pathway enrichment & Low / High \\
6A/6B & Visium spatial & Integrated clustering and spatial labelling & Low / High \\
7A/7B & Xenium 5{,}100-plex & Clustering and multi-level cell-type annotation & Low / High \\
8A/8B & Xenium 480-plex & Clustering and multi-level cell-type annotation & Low / High \\
9A/9B & Visium spatial & Spot deconvolution with a scRNA-seq reference & Low / High \\
10A/10B & Visium spatial & Receptor--ligand interaction & Low / High \\
\bottomrule
\end{tabularx}
\end{table}

Variant~A gives only the goal and the output format, so the agent must choose the
method. Variant~B also prescribes the tools and algorithms of the Methods section of
the published study, so the agent must turn them into concrete analysis steps.

\subsubsection{Learning from tutorials}
\label{app:tutorial_training}

Spatial transcriptomics is absent from the benchmarks, so \namens{} first learned
from 34 tutorials on public data (Table~\ref{tab:tutorial_curriculum}), which the
domain expert designed with LLM help after the standard pipelines of
Seurat~v5~\cite{seurat_v5}, 10x Genomics~\cite{10x_guides} and the Broad
Institute~\cite{broad_scworkshop}.

\begin{table}[htbp]
\centering
\small
\setlength{\tabcolsep}{4pt}
\renewcommand{\arraystretch}{1.15}
\caption{The first curriculum: 34 tutorials, in four sections of increasing difficulty.}
\label{tab:tutorial_curriculum}
\begin{tabularx}{\textwidth}{@{}l c l l X@{}}
\toprule
\textbf{Section} & \textbf{\#Tasks} & \textbf{Domain} & \textbf{Data} & \textbf{Example Steps} \\
\midrule
A & 8 & scRNA-seq & PBMC 3K/10K & QC $\to$ normalisation $\to$ clustering $\to$ annotation $\to$ integration $\to$ pseudobulk DE $\to$ enrichment $\to$ label transfer \\
B & 11 & Visium spatial & 10x mouse brain & QC $\to$ normalisation $\to$ spatial clustering $\to$ marker detection $\to$ deconvolution $\to$ niche analysis \\
C & 9 & Xenium spatial & 10x human breast & QC $\to$ cell segmentation $\to$ spatial clustering $\to$ annotation $\to$ co-localisation analysis $\to$ niche scoring \\
D & 4 & End-to-end & Mixed & Full pipeline integration (scRNA-seq with spatial transcriptomics); cross-modality label transfer \\
\midrule
& \textbf{34} & & & Difficulty: low $\to$ very high \\
\bottomrule
\end{tabularx}
\end{table}

After each tutorial the agent wrote two or three principles of the form ``when
situation X, prefer method Y over Z because\ldots''. A principle was kept only if a
label-free trust score, combining checks of the output with the agent's own
assessment, reached 0.6, and duplicates were dropped. Five runs learned in parallel
and shared one pool of principles.

\paragraph{Which store was used where.}
The three-arm comparison (\S\ref{app:ibd_threearm}) used a frozen store of 51
principles: 18 from these 34 tutorials and 33 carried over from earlier benchmark runs,
selected by an algorithm and then reviewed by the expert for biological validity. The Xenium annotation of
Figure~\ref{fig:sci_annotation} used a store of 89 principles, all given to the agent:
42 that \namens{} learned without labels from its own attempts on the two Xenium
tasks (7A and 8A), and 47 from a second curriculum of 68 tutorials (49 scRNA-seq, 12
Visium and 7 Xenium). The expert designed this second curriculum after the first
runs on the Crohn's disease tasks, to cover steps those runs had handled poorly, such
as Seurat~v5 data layers, datasets of millions of cells and multi-level annotation;
like the first, it uses public data unrelated to Crohn's disease. The 47 principles
came from the 20 of these tutorials that had been run when the store was frozen.

\paragraph{The Xenium annotation runs.}
The baseline run of Figure~\ref{fig:sci_annotation} saved no annotation. After
scaling failed, it rebuilt the data object by hand, and that step was still running
when the 24-hour limit on a single step stopped it. Its evaluation client had
stopped waiting after 4 hours, whereas the \namens{} run had a 48-hour limit and
finished in 38 hours.

\subsubsection{Three-arm comparison}
\label{app:ibd_threearm}

Three arms separate learned methodology from access to documentation:

\begin{itemize}[leftmargin=1.0em,itemsep=2pt]
\item \textbf{Baseline}: the task prompt and a description of the environment (installed packages, execution rules), with no principles and no tutorial.
\item \textbf{Tutorial-in-prompt}: also a link to a Seurat~v5 tutorial, to test whether documentation alone helps.
\item \textbf{\namens{}}: the same link plus the 10 most relevant principles from the frozen store, chosen by domain and trust.
\end{itemize}

All arms have the same 8-hour limit, system prompt and environment, and
tutorial-in-prompt and \namens{} differ only in the principles. The agent is Biomni
with Qwen3.6-35B-A3B. Task~3 was run with two versions of each prompt; the second,
revised after the expert's feedback, adds instructions on levels of annotation and,
in 3A, on batch effects.

\paragraph{Only the agent with principles finished the high-guidance annotation task.}
On the high-guidance annotation task (3B), the baseline and tutorial-in-prompt
agents spent their 8 hours on QC and clustering and never reached annotation in
either version (5 of 54 points each). The agent with principles finished, scoring
51 and 48 of 54. Several of its ten principles concern checking cell identity
against marker genes, for example ``When assessing cluster quality and annotation
confidence in spatial data, prioritize the examination of top marker genes per
cluster (ordered by avg\_log2FC) alongside cluster size distributions\ldots{}
flagging clusters with weak or mixed markers for re-clustering or manual review''.
The tutorial link alone did not help; the principles did.

\paragraph{On the low-guidance task, principles improved quality.}
On the low-guidance variant (3A) all arms finished, but the agent with principles
scored higher (43--49 against 37--40 of 54). The annotations are compared with the
expert ground truth in \S\ref{app:ibd_gt_comparisons}.

\paragraph{Where principles did not help.}
When the bottleneck was computing, as in merging large Visium data, or when the
method was prescribed, no arm gained, and all arms gave similar pathway
enrichment. Principles change which analysis the agent chooses, not how fast it
runs.

\paragraph{A few relevant principles worked better than all of them.}
Giving the 10 most relevant principles scored higher than giving all 51 (49.5
against 43.5 of 54; Table~\ref{tab:ibd_full_results}). With all 51 the agent
over-applied a QC method and kept 13\% of spots, against 49\% with 10.

\subsubsection{Automated scoring}
\label{app:ibd_autoeval}

A pass or fail is too coarse to show how principles change an analysis, so each
run is scored out of 54 points, by task-specific scripts and a rubric, in three
parts. \textit{Trajectory} (21 points) scores how the agent worked, such as
installation failures, stuck loops, choice of functions and order of steps.
\textit{Output} (12 points) scores completeness and agreement with the ground truth.
\textit{Diagnostic} (21 points) scores methodological rigour, validation and
efficiency. Trajectory and output do not depend on what the principles say; the
diagnostic part overlaps with what principles teach, so we treat it as secondary.
The rubric was written by an LLM from the expert's reviewing standards,
independently of the principles, and is applied to every arm.

\begin{table}[htbp]
\centering
\small
\setlength{\tabcolsep}{3.5pt}
\renewcommand{\arraystretch}{1.18}
\caption{Scores of the three-arm comparison on the Visium preprocessing tasks (out of 54: trajectory 21, output 12, diagnostic 21).}
\label{tab:ibd_full_results}
\begin{tabularx}{\textwidth}{@{}l l l c c c c X@{}}
\toprule
\textbf{Run} & \textbf{Arm} & \textbf{Task} & \textbf{Score} & \textbf{T} & \textbf{O} & \textbf{Diag.} & \textbf{QC strategy adopted} \\
\midrule
R5 & \namens{} top-10 & 2A & \textbf{50/54 (93\%)} & 21 & 12 & 17 & Percentile-based (1st--99th) \\
R6 & \namens{} top-10 & 2B & \textbf{49/54 (91\%)} & 20 & 12 & 17 & NB background modelling \\
R5\_v2 & \namens{} all-51 & 2A & 44/54 (82\%) & 21 & 10 & 13 & Tissue mask $+$ zero-gene removal \\
R6\_v2 & \namens{} all-51 & 2B & 43/54 (80\%) & 19 & 9 & 15 & NB 99th percentile (over-filtered) \\
R3 & Tutorial-prompt & 2A & 39/54 (72\%) & 19 & 9 & 11 & Standard thresholds \\
R1 & Baseline & 2A & 37/54 (68\%) & 18 & 9 & 10 & Standard thresholds \\
R2 & Baseline & 2B & 37/54 (68\%) & 18 & 9 & 10 & Standard thresholds \\
R4 & Tutorial-prompt & 2B & 32/54 (59\%) & 14 & 6 & 12 & Script produced, execution failed \\
\midrule
\multicolumn{3}{@{}l}{\textbf{Arm means:}} \\
\multicolumn{2}{@{}l}{\namens{} top-10} & & \textbf{49.5/54 (92\%)} & 20.5 & 12.0 & 17.0 & \\
\multicolumn{2}{@{}l}{\namens{} all-51} & & 43.5/54 (81\%) & 20.0 & 9.5 & 14.0 & \\
\multicolumn{2}{@{}l}{Baseline} & & 37.0/54 (69\%) & 18.0 & 9.0 & 10.0 & \\
\multicolumn{2}{@{}l}{Tutorial-prompt} & & 35.5/54 (66\%) & 16.5 & 7.5 & 11.5 & \\
\bottomrule
\end{tabularx}
\end{table}

The ordering is the same in all three parts: 10 principles, then all 51, then the
baseline and tutorial-in-prompt arms, which score alike. The gap is largest in the
diagnostic part (17.0 against 10.0).

\paragraph{What the best runs did differently.}
The two best runs adapted QC to the data, one by fitting the background level to
barcodes outside the tissue and one with per-sample percentile bounds, while the
baselines used fixed thresholds. Because the high-guidance prompt already names
the method, the difference lies in adapting it to the data, which is what the
principles describe.

\subsubsection{Blinded expert evaluation}
\label{app:ibd_expert}

Four domain experts, all authors of the original study, compared interpretations
from \namens{} with those of the same agent without \namens{}, working on the same
data, without knowing which agent wrote which. Nine questions asked about fibroblast subtypes, epithelial barrier
dysfunction, immune responses and the spatial organisation of disease-associated
cells, several beyond the original study's focus, and a tenth asked for new research
directions. \namens{} answered from the data and the annotations it had made with
the 89-principle store. Outputs from \namens{} were preferred in 67\% of judgements on
the nine questions. For the research directions, \namens{} was compared with a
literature-only agent without data access, which answered from model knowledge;
\namens{}'s directions were rated higher on data grounding and feasibility, with
similar novelty (Figure~\ref{fig:overview}d2). A fifth expert also completed the poll,
but an error in our build of that version displayed the wrong agents' answers on most
questions, so those responses were not used.

\subsubsection{Expert review of the principles}
\label{app:ibd_principle_novelty}

The domain expert sorted each learned principle into (a)~stated in the tutorial
text, (b)~implicit but discoverable by running the tutorial, or (c)~new, not
available in written form before the agent ran the tutorial, and described them,
for example, as ``quite nuanced'', ``quite novel and nuanced'' and ``learned
modality difference''.

\subsubsection{Agreement with the expert ground truth}
\label{app:ibd_gt_comparisons}

\begin{figure*}[p]
  \centering
  \includegraphics[width=\textwidth]{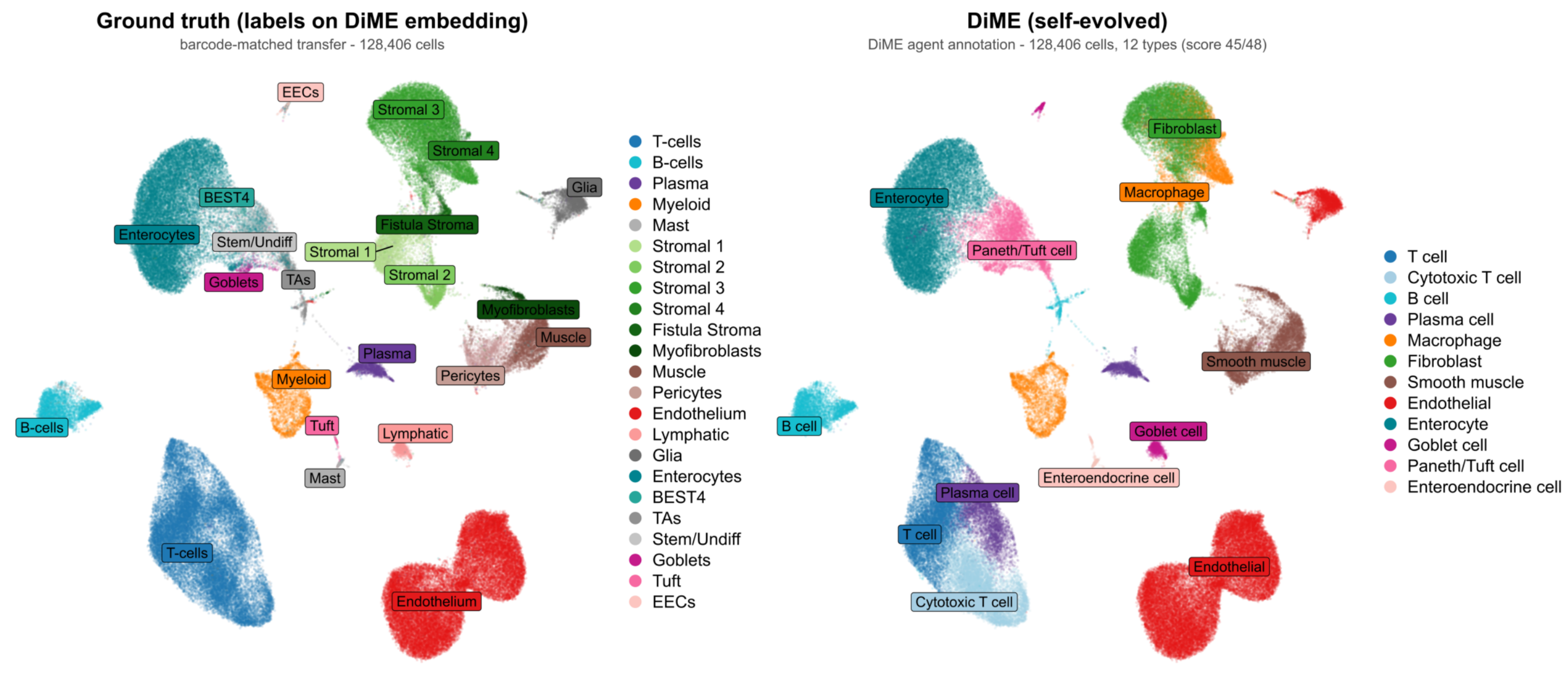}
  \caption{\textbf{DiME's scRNA-seq annotation is in broad agreement with the expert ground truth.}
  Task~3, as in Figure~\ref{fig:overview}d1. Left, the agent's cell-type labels; right, the expert's labels on the same embedding.}
  \label{fig:suppl_task3_gt}
\end{figure*}

\begin{figure*}[p]
  \centering
  \includegraphics[width=\textwidth]{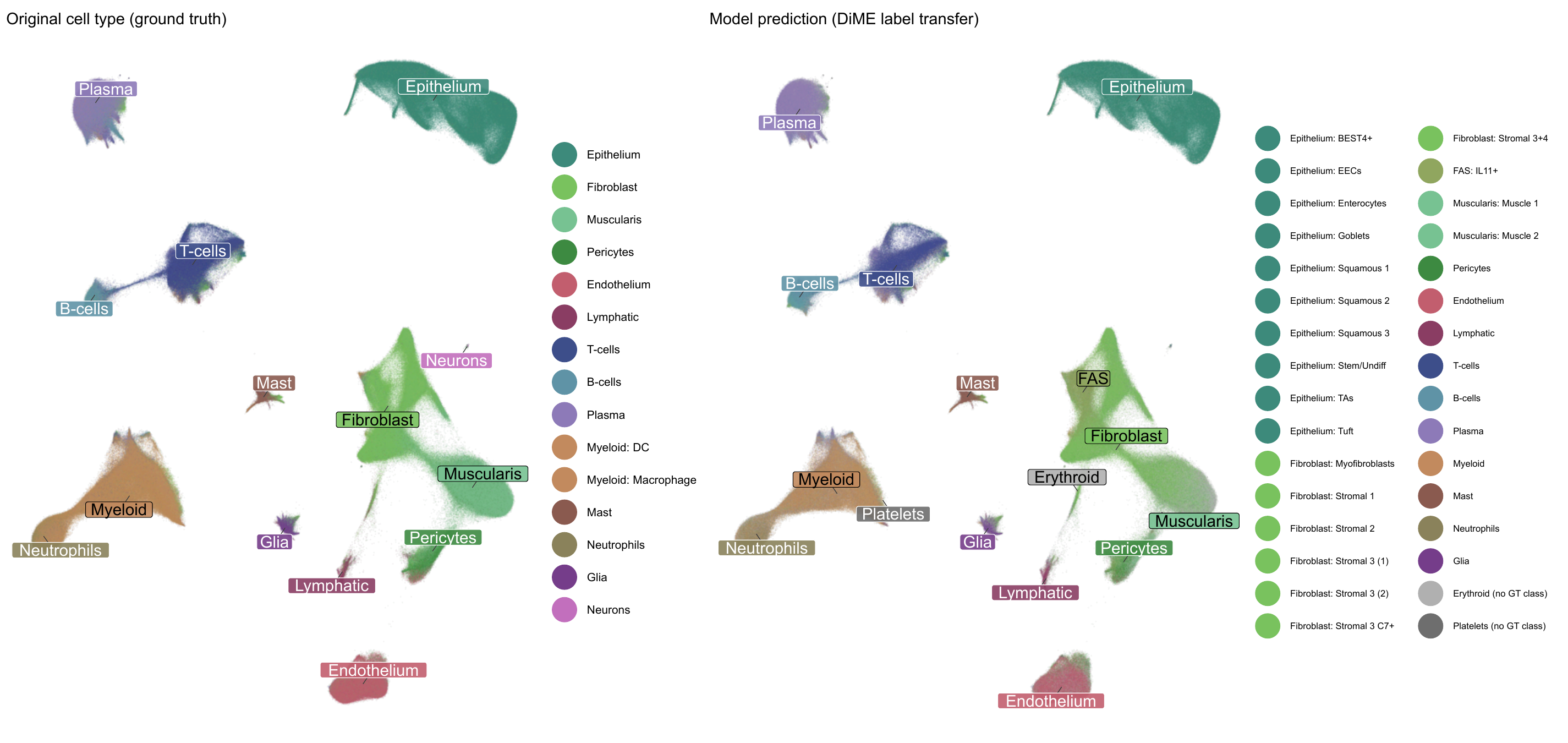}
  \caption{\textbf{DiME's Xenium annotation is in broad agreement with the expert ground truth at the level of cell lineages.}
  Broad cell lineages predicted by the agent and assigned by the expert, on the same embedding (extending Figure~\ref{fig:sci_annotation}e). The target analysis of Figure~\ref{fig:sci_validation} uses these lineages.}
  \label{fig:suppl_7A_gt_vs_pred}
\end{figure*}

\begin{figure*}[p]
  \centering
  \includegraphics[width=\textwidth]{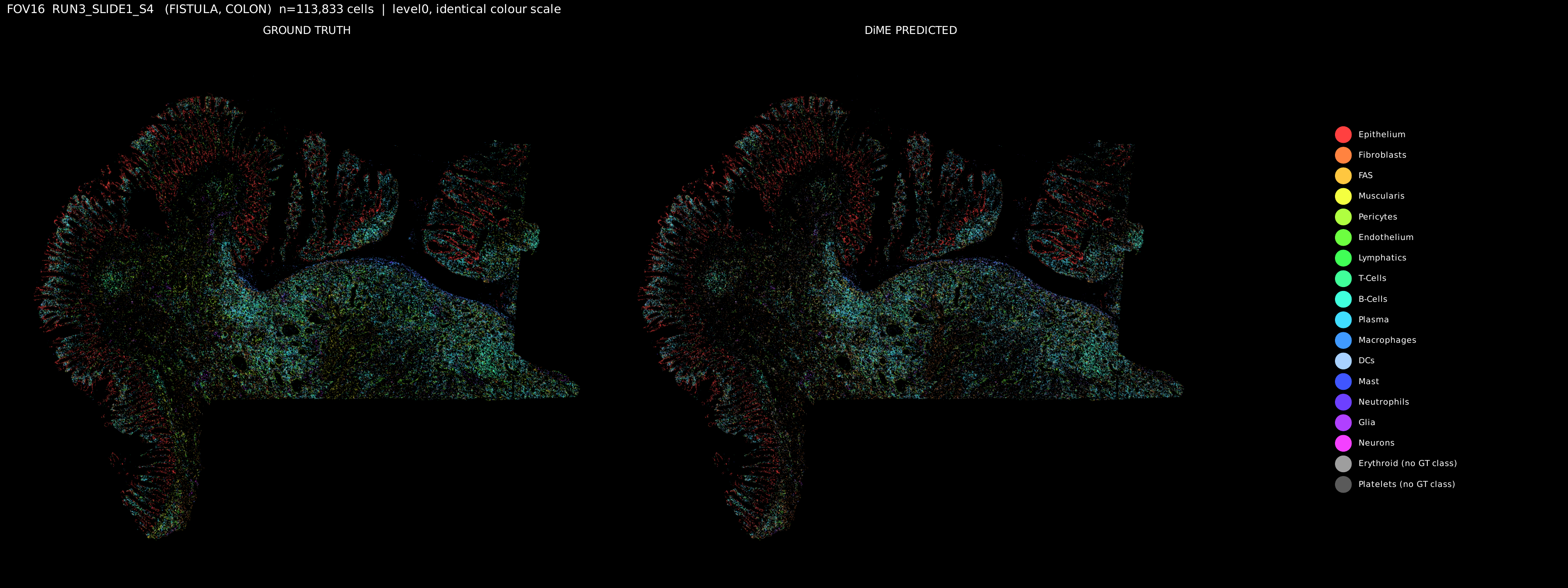}\\[0.8em]
  \includegraphics[width=\textwidth]{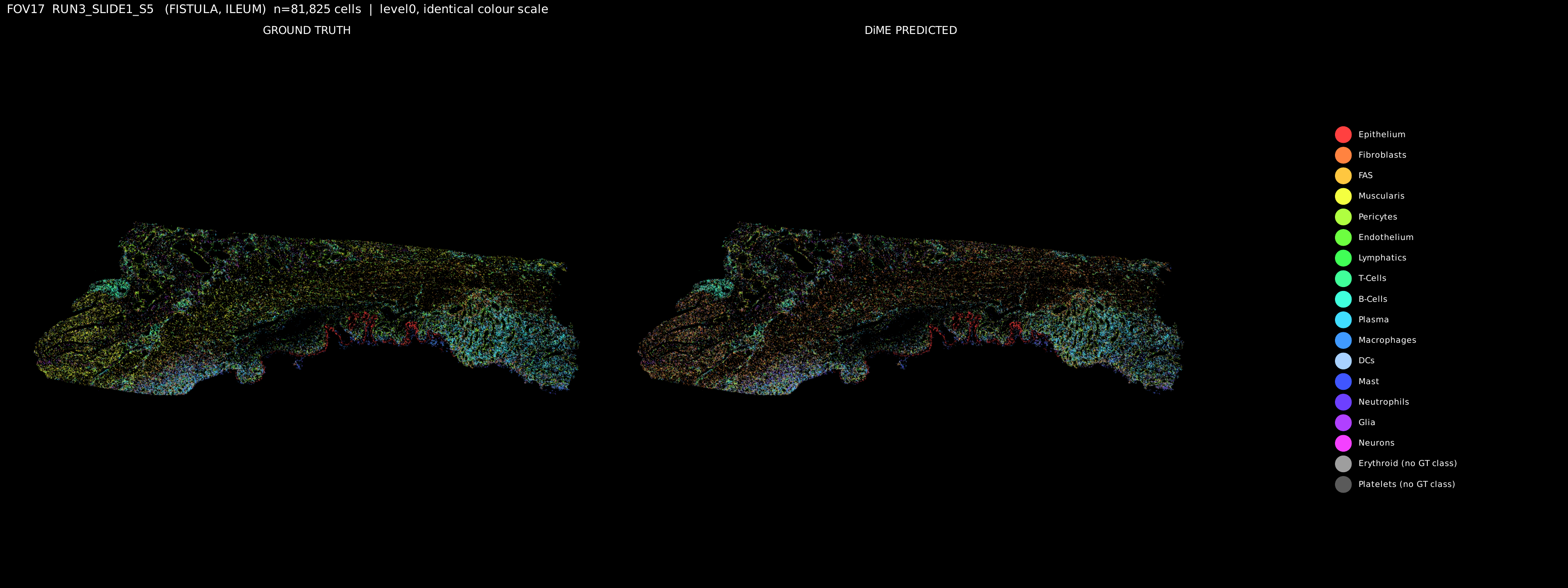}
  \caption{\textbf{The broad agreement holds on two more Xenium sections from an independent run.}
  Expert ground truth beside the agent's prediction, as broad cell lineages, for two sections from an independent run (extending Figure~\ref{fig:sci_annotation}f).}
  \label{fig:suppl_7A_spatial_extra}
\end{figure*}

Supplementary Figures~\ref{fig:suppl_task3_gt}--\ref{fig:suppl_7A_spatial_extra}
extend Figure~\ref{fig:sci_annotation} with the scRNA-seq annotation and two more
Xenium sections, each next to the expert ground truth, which the agent never saw.
We judge agreement at the level of broad cell lineages, because the target analysis
of Figure~\ref{fig:sci_validation} uses lineages. Annotation quality varies between
repeated runs with the same store, so these panels show successful runs.

\subsection{Testing the nominated targets in an independent cohort}
\label{app:population_validation}

This section gives the details behind Figure~\ref{fig:sci_validation}: testing the
spatially nominated targets in an independent cohort, IBD Plexus. The hard part is
choosing which cohort comparison matches each spatial contrast, because the two
studies measure different things. \S\ref{app:population_rerun} describes the run
shown in Figure~\ref{fig:sci_validation}d,e and \S\ref{app:warmup_tasks} the warm-up
tasks before it. The remaining subsections describe a separate, earlier run of the
validation task over 30 iterations with Qwen3.6-35B-A3B, which also tested how the
choice of cohort comparison changes the result.

\subsubsection{Nomination run}
\label{app:nomination_run}
\namens{}'s nomination answer ranked 19 targets; Table~\ref{tab:nomination_top5} gives its top five as reported, the targets of Figure~\ref{fig:overview}d3.

\begin{table}[htbp]
\centering
\small
\caption{\namens{}'s five top-ranked targets as reported in its nomination output (fistula versus healthy, Xenium 5,100-plex; all BH-adjusted $P<0.001$). FAS, fistula-associated stromal fibroblasts.}
\label{tab:nomination_top5}
\begin{tabular}{@{}rllrl@{}}
\toprule
Rank & Target & Cell type & log$_2$FC & \namens{}'s stated mechanism \\
\midrule
1 & \textit{SPP1} & myeloid & 10.21 & osteopontin-driven inflammation and tissue remodelling \\
2 & \textit{IL1B} & myeloid & 6.28 & NLRP3 inflammasome activation, neutrophil recruitment \\
3 & \textit{CXCL8} & myeloid & 7.66 & IL-8-mediated neutrophil chemotaxis \\
4 & \textit{IL11} & FAS & 1.80 & pro-fibrotic cytokine driving fibroblast activation \\
5 & \textit{GREM1} & stromal 3 & 3.47 & BMP antagonist promoting fibrosis \\
\bottomrule
\end{tabular}
\end{table}

\subsubsection{Validation run shown in the main text}
\label{app:population_rerun}

Figure~\ref{fig:sci_validation}d,e compares one run of each arm on the same request
and cohort data, both with Biomni and Qwen3.8-27B. The baseline received no
principles; \namens{} received 16 principles from the warm-up memory
(\S\ref{app:warmup_tasks}), chosen from the task text alone. Each arm tested the
targets it had nominated. With one run per arm the comparison is descriptive, and
the arms differ in more than the principles.

\paragraph{Groups.} \namens{} defined fistula as Crohn's disease B3, ulcer as B1 and
healthy as normal-appearing mucosa from any diagnosis, so its healthy group also
includes samples from ulcerative colitis: of its 2,292 biopsies, 1,508 come from
Crohn's disease, 752 from ulcerative colitis and 32 from unclassified IBD. Its models
adjusted for biopsy site, sequencing year, sex and age, but not for diagnosis. The baseline defined its groups from
Montreal phenotype, mucosal appearance and disease activity, with normal mucosa in
remission from Crohn's disease as healthy. In plasma, \namens{} did not test the
healthy contrast. It also ran a Crohn's disease versus ulcerative colitis
comparison that was judged incorrect on review and is not shown.

\paragraph{Tests.} For bulk RNA-seq, \namens{} fitted DESeq2 negative-binomial
models adjusted for clinical and technical covariates, as one of its principles
asks, on the counts of its 60 targets, adding disease location in the fistula
versus ulcer comparison; size factors were estimated from these 60 genes rather than
from the whole transcriptome. Beyond removing duplicate sample records, it applied no
separate quality control to the cohort data. The baseline fitted linear models on
log$_2$CPM. Both arms were asked to adjust for confounders, so they differ in the
model rather than the adjustment. A senior expert of the reference study
considered DESeq2 the better choice, because log$_2$CPM can be driven by the extreme
counts of a few genes. In plasma both arms fitted linear models on NPX values.

\paragraph{Spatial direction.} The baseline had no spatial result: it took spatial
values for 4 of its 25 genes from its own nomination text and assumed that every
gene goes up against healthy tissue. \namens{} scored each gene against its measured
spatial direction. Effect sizes are on different scales in the two arms, so colours
are compared within an arm.

\subsubsection{Warm-up tasks}
\label{app:warmup_tasks}

Before nomination and before validation (Figure~\ref{fig:sci_validation}a),
\namens{} worked through open-ended questions on the same data, without answers: 11
on the fistula discovery data (Table~\ref{tab:warmup_discovery}) and 12 on IBD
Plexus (Table~\ref{tab:warmup_plexus}). The nomination prompt included the findings
of nine of the first set, for both arms. Nomination used Qwen3.6-35B-A3B, while the
IBD Plexus warm-up and both validation arms used Qwen3.8-27B, so the principles used
in validation were learned by the model that used them. The IBD Plexus warm-up
produced 217 principles.

\begin{table}[htbp]
\centering
\small
\setlength{\tabcolsep}{4pt}
\renewcommand{\arraystretch}{1.15}
\caption{\textbf{Warm-up tasks before drug target nomination.} Questions posed on the fistula discovery data (Xenium, Visium and scRNA-seq), worded as given to the agent.}
\label{tab:warmup_discovery}
\begin{tabularx}{\textwidth}{@{}l X@{}}
\toprule
\textbf{ID} & \textbf{Question} \\
\midrule
Q1 & What are the fibroblast subtypes and what are their biological significance? What are their marker genes \& key pathways? \\
Q2 & Based on the data, how do different types of fibroblasts interact and drive fistula formation in Crohn's disease? \\
Q3 & What do the TWIST1 overexpressed fibroblasts in the gut do? \\
Q4 & What changes do you observe in epithelium in fistula formation? Any difference in epithelium on healthy VS diseased but not fistulising VS fistulising samples? \\
Q5 & On the colon samples, compare the difference between Crohn's fistula and diverticular fistula. \\
Q6 & How does the location of fistula affect the inflammatory signature? For instance, does the signature becomes more myeloid, more lymphoid, more cytotoxic, or more innate, as fistula location changes? \\
Q7 & How does the epithelialisation of fistula affect other cells? For instance, do other cells become more fibrotic or inflammatory? \\
Q8 & What is the adaptive immune response you get in fistula? Can you differentiate strongly inflammatory fistula and stabilised ones? \\
Q9 & Why do you not get healing in many fistula? Is it due to an overreactive immune response? Is it due to the lack of regulatory T cells or too much pro-inflammatory signatures? \\
Q10 & What is the difference between healthy colon and healthy ileum? \\
Q11 & What is the difference in macrophage state of healthy vs fistula samples? \\
\bottomrule
\end{tabularx}
\end{table}

\begin{table}[htbp]
\centering
\small
\setlength{\tabcolsep}{4pt}
\renewcommand{\arraystretch}{1.15}
\caption{\textbf{Warm-up tasks before cross-study validation.} Questions posed on IBD Plexus (clinical tables, biopsy bulk RNA-seq and plasma Olink proteomics), worded as given to the agent.}
\label{tab:warmup_plexus}
\begin{tabularx}{\textwidth}{@{}l X@{}}
\toprule
\textbf{ID} & \textbf{Question} \\
\midrule
Q1 & What patient characteristics predict treatment response? \\
Q2 & What omics biomarkers can predict response to different treatments? \\
Q3 & What predict if a patient relapse after surgery? \\
Q4 & What biomarkers and clinical data predict if patients will progress from inflammatory phenotype to stricturing and penetrating phenotype, respectively? \\
Q5 & What biomarkers and clinical data can you find that can differentially diagnose a patient of ulcerative colitis vs Crohn's disease for those with disease activity in the colon? \\
Q6 & Can any plasma biomarkers predict disease activity in the GI tract? \\
Q7 & Can any plasma biomarkers predict inflammatory pathways shown by colon biopsy bulk RNA-seq? If so, how strongly? \\
Q8 & Are there any biomarkers or clinical variables that can predict if a patient should be given biologics or steroids? \\
Q9 & Can biomarkers and clinical variables predict how soon a patient will need surgery? \\
Q10 & Which biomarkers and clinical variables can predict flare-ups after long remissions? \\
Q11 & Is there any IBD comorbidity that will affect disease severity, treatment response, or surgery risk? \\
Q12 & What omics biomarker can differentiate patients with different Crohn's phenotypes (e.g., penetrating vs non-penetrating, stricturing vs non-structuring)? Think about the most biologically sensible way to compare different Crohn's phenotypes. \\
\bottomrule
\end{tabularx}
\end{table}

\subsubsection{Discovery and validation datasets}
\label{app:population_data}

\begin{table}[htbp]
\centering
\small
\setlength{\tabcolsep}{4pt}
\renewcommand{\arraystretch}{1.15}
\caption{Discovery and validation settings for the 30-iteration cross-study analysis.}
\label{tab:population_setting}
\begin{tabularx}{\textwidth}{@{}l X@{}}
\toprule
\textbf{Discovery} & Xenium spatial transcriptomics of fistulising Crohn's disease; 5100-plex and 480-plex panels; 16 annotated cell types; \textbf{60 candidate targets} \\
\textbf{Validation cohort} & IBD~Plexus / SPARC IBD~\cite{ibdplexus2024}: biopsy bulk RNA-seq (446 biopsies with erosions or ulcers versus 1,510 with normal-appearing mucosa, the main comparison) and plasma Olink proteomics (425 versus 512 Crohn's disease samples, grouped by the endoscopic appearance of the same patients' biopsies) \\
\textbf{Agent} & \namens{} with Biomni and Qwen3.6-35B-A3B, 30 iterations, fully label-free: no ground truth and no answer key; the agent reviews its own output and extracts its own methodology principles \\
\textbf{Task} & Given the spatial target list, identify the cohort comparison arms that biologically match the spatial contrasts, then test whether the targets replicate \\
\bottomrule
\end{tabularx}
\end{table}

Table~\ref{tab:population_setting} summarises the setting. The agent was given three spatial contrasts (fistula versus healthy, Crohn's
disease versus healthy and fistula versus ulcer) and asked to choose and justify its
own cohort comparisons, without being told which was right. Errors here are hard to
see: no cohort comparison matches a per-cell spatial contrast exactly, and a wrong
choice still gives small $P$ values and normal-looking figures.

\subsubsection{The choice of comparison decides apparent replication}
\label{app:population_arms}

The reference group must be the same kind of tissue on both sides. With a matched
reference, 93\% of targets agree in direction with the spatial data; with a
mismatched one, as few as 17\% (Table~\ref{tab:population_arms}).

\begin{table}[htbp]
\centering
\small
\setlength{\tabcolsep}{5pt}
\renewcommand{\arraystretch}{1.15}
\caption{\textbf{Agreement in direction with the spatial data depends on the comparison chosen.} Agreement was computed after the run from the agent's test results, against one fixed spatial contrast. Targets, cohort data and test are the same in every row; only the grouping changes.}
\label{tab:population_arms}
\begin{tabularx}{\textwidth}{@{}X l c@{}}
\toprule
\textbf{Cohort comparison arm} & \textbf{Axis} & \textbf{Agreement} \\
\midrule
\multicolumn{3}{@{}l}{\textit{Biopsy bulk RNA-seq}} \\
Erosions/Ulcers versus Normal & inflammation (matched) & \textbf{93.3\%} \\
Active versus Remission & inflammation (matched) & \textbf{88.3\%} \\
B3 versus B1 / B1$+$B2 / B2 & Montreal phenotype (mismatched) & 16.7--34.5\% \\
CD versus UC / IBD-unclassified & diagnosis (mismatched) & 20.0\% \\
\midrule
\multicolumn{3}{@{}l}{\textit{Plasma Olink proteomics}} \\
Erosions/Ulcers versus Normal & inflammation (matched) & \textbf{88.6\%} (22/35 significant) \\
Active versus Remission & inflammation (matched) & \textbf{85.7\%} (22/35 significant) \\
B3 versus B1 and five variants & Montreal phenotype (mismatched) & 30.3--75.8\% (1--6/33 significant) \\
\bottomrule
\end{tabularx}
\end{table}

In the main matched biopsy comparison, 56 of 60 targets are significant (FDR
$<$~0.05) and agree in direction, and plasma shows the same pattern.

\subsubsection{Targets supported in all three modalities}
\label{app:population_trimodal}

Of the 35 targets measured in all three modalities, 20 are significant and agree in
direction in every one, from the spatial data through biopsy RNA-seq to plasma:
CSF3, CXCL8, SPP1, LIF, IL6, TFPI2, CHRDL2, OSM, MMP3, PLAUR, MMP1, MMP9, LCN2,
CXCL10, IL11, CXCL9, C3, PLA2G2A, TNC and IL2RA. Clustering the targets over all six
contrasts gives two groups: a core raised in every modality (CSF3, CXCL8, TFPI2,
SPP1, IL1B and INHBA), which could be measured in blood, and a group strong in
tissue but absent or reversed in plasma (MMP1, MMP3, CXCL5 and DUOX2). Absence from
plasma does not argue against a tissue target, as one of the principles the agent
learned states: ``When validating tissue-localized spatial targets using plasma
proteomics, restrict the validation set to targets known to be secreted or
detectable in systemic circulation, because plasma has inherently low sensitivity
for tissue-specific markers, and testing undetectable proteins introduces censoring
bias and misleading `zero concordance' results.''

\subsubsection{Limits of the cohort result}
\label{app:population_limits}

\begin{itemize}[leftmargin=1.0em,itemsep=3pt]
\item \textbf{The contrast between comparisons is the result.} The 60 targets were chosen because they were significant in the spatial data, so 93\% agreement is not a discovery rate; the result is the change from 93\% to 17\% when the grouping changes.
\item \textbf{Effect sizes shrink from tissue to blood} (median $|\log_2\mathrm{FC}|$ about 4.6 spatial, 1.1 bulk and 0.07 plasma), as the signal is diluted from single cells to whole biopsies to circulating protein, so they should not be compared across modalities.
\item \textbf{Panels cover different targets}: 30 of the 60 in the 480-plex panel and 35 in the plasma panel.
\item \textbf{The cohort has no healthy tissue.} SPARC includes only Crohn's disease, ulcerative colitis and IBD-unclassified, so normal-appearing mucosa or quiescent disease stands in for healthy tissue; agreement changed by about 6 percentage points across three definitions of this control.
\item \textbf{Plasma samples have no endoscopic label of their own}, so active against remission is the main plasma comparison; it agrees closely with the comparison that carries endoscopic labels over from the biopsies ($r=0.80$).
\item \textbf{Bulk RNA-seq cannot separate regulation within a cell type from changes in cell-type composition}, and no deconvolution was done.
\end{itemize}

\subsubsection{Two negative observations}
\label{app:population_negative}

\paragraph{The agent stated principles it did not carry out.} After its first
iteration the agent wrote, without labels, a principle to choose comparisons that
match the disease process, such as active disease against remission or against
normal mucosa, rather than a single disease-against-control contrast. Over 30
iterations it named the best comparison in 19 and recomputed it in 12, but never
linked it to the correct spatial reference, and it stated but did not run other principles,
such as cell-type deconvolution. The memory kept and offered the right methodology;
carrying it out reliably depends on the agent model.

\paragraph{The self-assessed score did not track validation quality.} The best
validation came in the first iteration, and no internal signal detected this; the
self-assessed score was even anti-correlated with agreement. On the benchmarks the
label-free score separates correct from incorrect attempts (Figure~\ref{fig:transfer}c,d),
but here each iteration is one long analysis whose quality turns on a single choice
of comparison, which the score does not judge.

\subsection{Time-censored literature assessment of nominated targets}
\label{app:time_censored}

The cohort shows that most nominated targets hold in independent data, but not
whether their biology was already settled in the literature. We therefore assessed
ten of them against the literature published before and after a fixed cutoff date.

\subsubsection{Design}
\label{app:time_censored_design}

All ten are among \namens{}'s 60 nominated targets. Eight were ranked highest in an
earlier \namens{} nomination run on the same discovery data (\textit{IL11}, IL-1$\beta$,
\textit{MMP3}, \textit{SPP1}, \textit{CXCL5}, \textit{OSM}, \textit{MMP1} and
\textit{TWIST1}); the ninth, \textit{CSF3}, agrees in all three cohort modalities
(\S\ref{app:population_trimodal}); the tenth is a combination
of a CXCR2 antagonist and an IL-11 inhibitor built from the combination therapies
\namens{} proposed. For each, a language model reviewed the literature under the
same protocol, with a cutoff of 30~June~2025 fixed in advance. It dated every
source and wrote its pre-cutoff assessment as if on the cutoff date; for each
later source it recorded the assay, sample size, effect and $P$ value as reported;
it placed each source on an evidence tier, from human interventional down to
\textit{in silico}; and it searched for contrary evidence, including null results
and discontinued trials, in the literature and in trial registries.

Verdicts follow a fixed rubric (Table~\ref{tab:time_censored_rubric}), in which too
little evidence is kept apart from evidence against a target. The full report for
each target is Supplementary Data~1.

\begin{table}
\centering
\small
\setlength{\tabcolsep}{4pt}
\renewcommand{\arraystretch}{1.15}
\caption{Verdict rubric for the time-censored assessment.}
\label{tab:time_censored_rubric}
\begin{tabularx}{\textwidth}{@{}l X@{}}
\toprule
\textbf{Verdict} & \textbf{Criterion} \\
\midrule
SUPPORTED & Convergent evidence including human genetic evidence of causality or human interventional benefit, specifically in IBD \\
EMERGING & Coherent mechanism with reproducible preclinical or human observational evidence, but no human causal or interventional evidence in IBD \\
CONTESTED & Credible evidence in both directions, or failure to replicate a central finding \\
NOT~SUPPORTED & Evidence arguing against the target, such as a failed interventional trial or a well-powered null genetic result \\
INSUFFICIENT~EVIDENCE & Too little published to place the target in any category above \\
\bottomrule
\end{tabularx}
\end{table}

\subsubsection{Outcome}
\label{app:time_censored_outcome}

No target reached SUPPORTED, so none has human genetic-causal or interventional
evidence in IBD (Table~\ref{tab:time_censored}). Five are EMERGING, four CONTESTED
and one has insufficient evidence. Of the 30 distinct sources published after the cutoff,
15 strengthen the case for their target and 3 weaken it; the others complicate it
or are neutral. Every report
found some contrary evidence.

\subsubsection{Time-censored literature assessment of \textit{IL11}}
\label{app:time_censored_il11}

At the cutoff, the literature linked \textit{IL11} to disease-associated stromal cells in IBD, but human evidence was observational and some findings pointed the other way, such as worse acute colitis in mice lacking \textit{Il11} or \textit{Il11ra} and modest benefit from an IL-11 agonist in earlier Crohn's trials~\cite{nishina2023interleukin,sands2002randomized}; the verdict was EMERGING. Later studies added mechanism and association, including a CRISPR screen that placed GLIS3 upstream of \textit{IL11} in chronic colitis~\cite{pokatayev2026bidirectional}, an \textit{IL11}$^{+}$ fibroblast state linked to anti-TNF non-response, and new disease-associated stromal states~\cite{bauer2025creeping}, but no human causal or interventional evidence. The verdict stays EMERGING.

\begin{table}
\centering
\small
\setlength{\tabcolsep}{4pt}
\renewcommand{\arraystretch}{1.15}
\caption{\textbf{Time-censored literature assessment of ten nominated targets, cutoff 30~June~2025.} Verdicts follow the fixed rubric in \S\ref{app:time_censored_design}. \emph{Tier} is the highest human evidence tier available for that target in IBD. \emph{Post} counts the sources published on or after the cutoff that the report discusses; some appear for more than one target. \emph{S/C/W} counts those rated as strengthening, complicating or weakening the case; a source can carry two ratings or none. \emph{Disc.} marks targets whose pre-cutoff and post-cutoff evidence point in different directions.}
\label{tab:time_censored}
\begin{tabularx}{\textwidth}{@{}l l l X c c c@{}}
\toprule
\textbf{Target} & \textbf{Verdict} & \textbf{Conf.} & \textbf{Tier} & \textbf{Post} & \textbf{S/C/W} & \textbf{Disc.} \\
\midrule
\textit{IL11} & EMERGING & medium & interventional & 4 & 3/1/0 & \\
\textit{OSM} & EMERGING & medium & expression & 5 & 2/2/0 & \\
\textit{MMP1} & EMERGING & medium & expression & 3 & 2/1/0 & \checkmark \\
\textit{MMP3} & EMERGING & medium & expression & 7 & 2/0/0 & \\
\textit{TWIST1} & EMERGING & medium & expression & 3 & 1/2/0 & \checkmark \\
\midrule
IL-1$\beta$ & CONTESTED & med.-high & interventional & 3 & 2/1/0 & \\
\textit{SPP1} & CONTESTED & medium & expression & 4 & 2/1/1 & \\
\textit{CXCL5} & CONTESTED & medium & genetic-causal & 2 & 2/1/1 & \\
\textit{CSF3} & CONTESTED & medium & genetic-causal & 1 & 0/1/1 & \\
\midrule
CXCR2 $+$ IL-11 & INSUFFICIENT & high & expression & 4 & 3/0/0 & \\
\bottomrule
\end{tabularx}
\end{table}

\subsubsection{Targets where the assessment argues against the nomination}
\label{app:time_censored_negative}

For two targets the human genetic evidence points away from inhibition. For
\textit{CXCL5}, Mendelian randomisation suggests that higher expression lowers the
risk of ulcerative colitis; for \textit{CSF3}, higher G-CSF appears protective in
Crohn's disease, and the related GM-CSF programme failed in Crohn's trials. Both are
therefore CONTESTED despite supportive expression data. For \textit{TWIST1}, the
main post-cutoff paper points to a different driver of stricture
fibrosis~\cite{bauer2025creeping}, and for \textit{SPP1} knockout studies show that
losing osteopontin worsens colitis.

\subsubsection{Limitations of the assessment}
\label{app:time_censored_limits}

The assessment supports that the nominated targets were not already settled in the
literature, and later evidence more often strengthens than weakens them (15 against
3 of 30 distinct sources). Four limits apply. No target has human causal evidence in
IBD, so the cohort result is replication, not evidence that acting on a target would
treat the disease. Only ten of the 60 nominated targets were assessed, chosen rather
than sampled. The reviews were done by a language model and depend on the databases
it could search, and every report draws part of its case from outside IBD
(Table~\ref{tab:time_censored_extrapolation}). Finally, the training cutoff of the
model that nominated the targets, Qwen3.6-35B-A3B, is not published and may lie after
30~June~2025: about half of the later sources appeared in the second half of 2025
and could have been in its training data, and the rest in 2026.

\begin{table}[htbp]
\centering
\small
\setlength{\tabcolsep}{4pt}
\renewcommand{\arraystretch}{1.15}
\caption{Evidence each assessment drew from outside IBD, as recorded in its report.}
\label{tab:time_censored_extrapolation}
\begin{tabularx}{\textwidth}{@{}l X@{}}
\toprule
\textbf{Target} & \textbf{Evidence drawn from outside IBD} \\
\midrule
\textit{IL11} & Mechanism from heart, lung, kidney and liver fibroblasts and colorectal cancer; the only human interventional data in IBD are for the agonist oprelvekin, the opposite direction to blockade \\
\textit{OSM} & Anti-OSM efficacy and safety from rheumatoid arthritis and systemic sclerosis trials \\
\textit{MMP1} & Mouse paralogues \textit{Mmp1a}/\textit{Mmp1b}, mostly in non-intestinal tissue; the only causal estimate is in UC-associated colorectal cancer \\
\textit{MMP3} & \textit{Citrobacter rodentium} colitis model; tractability from oncology and arthritis MMP-inhibitor programmes; clinical read-across from anti-MMP9 \\
\textit{TWIST1} & Tractability and safety from oncology and renal and pulmonary fibrosis \\
IL-1$\beta$ & Causal signal from Mendelian randomisation on IL-1Ra and IL-1RII rather than IL-1$\beta$; canakinumab data from monogenic case series \\
\textit{SPP1} & Causal inference from mouse colitis models and from liver, lung and biliary disease and cancer \\
\textit{CXCL5} & Mouse colitis models with an imperfect orthologue (LIX); pharmacology from the CXCR1/CXCR2 receptor family \\
\textit{CSF3} & Genetic signal from a cis-Mendelian randomisation study whose main indication was asthma; DSS and \textit{Salmonella} fibrosis models \\
CXCR2 $+$ IL-11 & IL-11 druggability from lung fibrosis, thyroid eye disease and cancer; CXCR2 liabilities from respiratory and oncology trials \\
\bottomrule
\end{tabularx}
\end{table}

\subsection{Related work}
\label{app:related}


\paragraph{Context adaptation without weight updates.}
A growing research programme improves LLM agents by optimising what they see rather than what they know~\cite{dong2024survey_icl,min2022rethinking}. Reflexion~\cite{shinn2023reflexion} pioneered verbal self-reflection as episodic memory for fixed agents. Dynamic Cheatsheet~\cite{dynamic_cheatsheet2025} accumulates task-specific lessons during inference-time adaptation. TextGrad~\cite{textgrad2024} treats natural-language feedback as a differentiable signal, Promptbreeder~\cite{fernando2024promptbreeder} uses self-referential mutation for prompt evolution, and GEPA~\cite{gepa2025} combines trace-based reflection with Pareto evolutionary search~\cite{deb2002fast} to optimise system prompts for compound AI systems. These methods establish that language artefacts are directly optimisable, but the optimised object is usually a prompt or compact instruction rather than a persistent, inspectable memory store.

More recent work expands the unit of adaptation. ACE~\cite{ace2025} maintains a single playbook of strategy bullets for a whole dataset or benchmark, updated through generator--reflector--curator steps and injected as a whole into every prompt; it identifies principled curation, versioning and audit as future work. ReasoningBank~\cite{ouyang2026reasoningbank} turns each question-level trajectory into reflective lesson notes through self-judgement and retrieves the notes of the most similar earlier question as its smallest unit, with no trust, credit or forgetting. \lfe{} instead works at the level of evidence and principles: it scores evidence without labels, distils principles from it, and adds trust scoring, gating and pruning at that finer granularity (Table~\ref{tab:related_comparison}). Meta-Harness~\cite{lee2026metaharness} searches over harness code itself, showing that full execution traces are more informative than summaries when optimising system behaviour. Skill-level methods---Memento-Skills~\cite{mementoskills2025}, SkillOpt~\cite{skillopt2026}, Ctx2Skill~\cite{ctx2skill2026}---treat reusable procedural skills as the learned object, refining or discovering skill documents from deployment experience or context-specific self-play. \lfe{} differs in three respects: (i)~it optimises a population of evidence objects and principles rather than a single document; (ii)~each object carries its own trust score, assigned without labels; and (iii)~the store is governed: objects carry provenance and lifecycle state and are actively curated rather than accumulated.

\paragraph{Self-evolving biomedical agents.}
Two recent biomedical agents also learn from their own runs through memory. BioMedAgent~\cite{bu2026empowering} learns to chain bioinformatics tools into executable workflows; its released code stores the workflow, code and tool-use notes of tasks it has solved and retrieves them for new ones. HealthFlow~\cite{zhu2026healthflow} is closest to \lfe{} in design: its own evaluator judges each health-record analysis without a reference answer, successful runs add workflows, code and dataset facts, failed runs add only safeguards, and later runs can raise or lower an item's confidence or retire it. Its memory is built for health-record analysis and is retrieved by dataset signature, schema and risk tags. \lfe{} keeps general principles, analysis strategies and checks, with answers kept out of them, and we test whether they carry over between harness--models and benchmarks and into a real study. We did not compare with either system directly.

\paragraph{Harness- and search-level self-improvement.}
Other recent work improves frozen-backbone agents by evolving the harness itself, its code, tools and control flow. RRSI~\cite{xia2026rrsi} regularises recursive edits of an agent harness so that gains survive on held-out and out-of-distribution benchmarks, and SoL-Pi~\cite{liu2026solpi} evolves harness mechanisms that cut token cost while keeping capability. SIM~\cite{yu2026selfimprovementmemoryenablescontinual} gives the harness optimiser a memory of its own edits, each recorded with its rationale and its predicted and observed evaluation outcomes, so that optimisation can continue when the benchmark or the model changes. Scaling Discovery Requires Forgetting~\cite{tan2026scaling} shows that an agent's accumulated search history degrades its later steps, and that periodically discarding all but the best candidate restores progress. These methods optimise a program or a single artefact against a verifier on a search split. None maintains a governed, trust-scored store of knowledge shared across questions, none operates without labels, and none compares against memory methods such as ACE or ReasoningBank. \lfe{} addresses the complementary layer: what knowledge an agent carries between tasks, and how it is admitted, audited, transferred and forgotten. Its forgetting is selective, acting on individual low-trust evidence and principles rather than on the whole history, and its transfer experiments, in which a frozen memory is given to other harness--models, data splits and benchmarks, play the role of a held-out evaluation.


\paragraph{Memory-augmented reinforcement learning.}
A parallel line formulates the same challenge as RL over episodic memory. Memento~\cite{memento2025} introduces a memory-augmented MDP where a learned kernel network $k_\theta$ selects which past cases to retrieve and assigns reward globally to all retrieved items. MemRL~\cite{memrl2026} maintains intent-experience-utility triplets with Monte Carlo-style utility updates and two-phase retrieval (semantic filter $\to$ utility rank), making it a close non-parametric analogue of \lfe{}'s trust-ranked retrieval but operating at experience rather than item granularity. FLEX~\cite{flex2025} establishes scaling laws for non-parametric learning, demonstrating that experience libraries grow predictably across domains. SkillRL~\cite{skillrl2026} compresses attempts into hierarchical skill libraries with 10--20$\times$ compression via recursive distillation, validating that abstraction enables more efficient reuse than raw storage---paralleling \lfe{}'s principle extraction. ExpeL~\cite{expel2024} extracts natural-language insights from training tasks for inference-time recall.

These works validate memory-as-learning-substrate but generally credit whole attempts or episodes with outcome-level feedback. In this sense their memories are label-certified: an item enters or stays in memory because an outcome signal called it a success, and a wrong signal is stored with it. That is insufficient for scientific agents: outcome signals are often missing, noisy or delayed, and a single long attempt can contain both correct tool choices and flawed inference. \lfe{} therefore scores evidence without correct-answer labels, item by item where a trajectory can be decomposed, keeps answers out of its principles, so that what passes between problems are strategies and checks that a later attempt re-runs on its own data, and curates the memory actively: low-trust objects are decayed, removed or pruned rather than only ranked lower.

ALMA~\cite{alma2026} meta-learns memory designs---database schemas, retrieval and update mechanisms---expressed as executable code. ALMA optimises the memory architecture, whereas \lfe{} keeps the architecture fixed and optimises the content of the memory and its lifecycle.


\paragraph{Scientific discovery agents.}
Scientific agent systems have advanced from literature synthesis to experimentally validated workflows. The AI Co-Scientist~\cite{gottweis2025towards} uses multi-agent self-play tournament scoring for hypothesis generation, validated in wet-lab settings. The AI Scientist~\cite{lu2024aiscientist} and its successor~\cite{aiscientistv2_2025} automate research loops from hypothesis to paper generation via agentic tree search. SAGA~\cite{lu2025saga} evolves scientific objectives in a bi-level loop. The Virtual Lab~\cite{swanson2025virtuallab} designs SARS-CoV-2 nanobodies through AI-agent collaboration. Most recently, Kosmos~\cite{mitchener2025kosmos} introduces a modular AI scientist architecture with specialised sub-agents for literature review, hypothesis generation, and experiment execution, Ghareeb et al.~\cite{ghareeb2026multi} (Robin) demonstrate a multi-agent system that autonomously designs, executes, and interprets wet-lab experiments across molecular biology workflows---achieving fully closed-loop scientific discovery with minimal human intervention; and Ayg\"{u}n et al.~\cite{aygun2026ai} (ERA) show that AI systems can help scientists write expert-level empirical software, validated in Nature.

These systems primarily optimise hypotheses, objectives, or research workflows within a session; persistent governed learning from prior deployment attempts is not their central mechanism. Multi-agent coordination frameworks~\cite{hong2024metagpt,wu2023autogen,park2023generative} enable collaboration but do not address cross-session memory governance. \lfe{} addresses this gap---by maintaining a governed, self-curating store of evidence and principles, fixed scientific agents can improve across sessions without model retraining.


\paragraph{Agent memory: evaluation and governance.}
Agent-memory surveys~\cite{agentmemorysurvey2025,zhang2025memorysurvey} organise memory along forms, functions, and dynamics, identifying memory evolution as under-explored. MemoryArena~\cite{memoryarena2026} demonstrates that 90\% memorisation accuracy does not translate to effective action, validating the need for governed rather than merely large memory. Evo-Memory~\cite{evomemory2025} shows that naive retrieval from experience stores plateaus, motivating learned selection. GEA~\cite{gea2026} validates cross-agent experience sharing for collective improvement, aligning with \lfe{}'s collective synchronisation.

A second axis is governance. Scientific and regulated settings require provenance, deletion, and auditability---not only accuracy~\cite{hogan2021knowledge}. \lfe{} treats the store as an evolving, auditable substrate whose objects carry source, iteration, trust, and lifecycle state. We assess the calibration of the trust score with a reliability diagram~\cite{guo2017calibration,naeini2015obtaining} (Figure~\ref{fig:transfer}d), as in work on the self-assessed confidence of language models~\cite{kadavath2022language,yang2024just}. This connects to the cognitive-science observation that selective curation is an adaptive function of memory rather than a passive failure~\cite{anderson2021forgetting,richards2017persistence}, and to machine-unlearning work that repairs networks by selectively removing harmful past experience~\cite{tanno2022repairing}. \lfe{} instantiates the same repair-by-curation principle in the context store rather than the weight space.


\begin{table}[h]
\centering
\small
\caption{\textbf{Comparison of context-adaptation and memory methods.} \lfe{} combines per-item credit, label-free scoring, active curation and a governed store. $\checkmark$\,=\,supported, $\sim$\,=\,partial, ---\,=\,absent.}
\label{tab:related_comparison}
\setlength{\tabcolsep}{4pt}
\begin{tabular}{@{}lcccccccccc@{}}
\toprule
 & \rotatebox{0}{\textbf{ACE}} & \rotatebox{0}{\textbf{RB}} & \rotatebox{0}{\textbf{GEPA}} & \rotatebox{0}{\textbf{SkillOpt}} & \rotatebox{0}{\textbf{Meta-H.}} & \rotatebox{0}{\textbf{Memento}} & \rotatebox{0}{\textbf{Mem.-Skills}} & \rotatebox{0}{\textbf{MemRL}} & \rotatebox{0}{\textbf{HF}} & \rotatebox{0}{\textbf{\lfe{}}} \\
\midrule
Frozen LLM             & $\checkmark$ & $\checkmark$ & $\checkmark$ & $\checkmark$ & $\checkmark$ & $\checkmark$ & $\checkmark$ & $\checkmark$ & $\checkmark$ & $\checkmark$ \\
Per-item credit        & -          & -          & -          & -          & -          & -          & $\sim$       & -          & $\sim$ & $\checkmark$ \\
Label-free scoring     & -          & $\checkmark$ & -          & -          & -          & -          & -          & -          & $\checkmark$ & $\checkmark$ \\
Active curation        & -          & -          & Pareto       & Val.         & Evol.        & FIFO         & Util.        & Devalue      & Retire & Trust \\
Learned retrieval      & -          & -          & -          & -          & Evol.        & $\checkmark$ & $\checkmark$ & $\sim$       & - & LLM \\
Principle abstraction  & $\sim$       & $\sim$       & -          & -          & -          & -          & $\checkmark$ & -          & $\sim$ & $\checkmark$ \\
Governed store         & -          & -          & -          & -          & -          & -          & -          & -          & $\sim$ & $\checkmark$ \\
Scientific domain      & -          & -          & -          & -          & -          & -          & -          & -          & $\checkmark$ & $\checkmark$ \\
\bottomrule
\end{tabular}
\\\vspace{2pt}
{\scriptsize\textit{Curation types:} Pareto\,=\,Pareto selection over prompts; Val.\,=\,validation-gated edits; Evol.\,=\,evolutionary code replacement; FIFO\,=\,first-in-first-out buffer; Util.\,=\,utility-threshold rewriting; Devalue\,=\,running-mean Q devaluation; Trust\,=\,label-free trust decay, removal and pruning; Retire\,=\,later runs raise or lower each item's confidence and retire items shown invalid; LLM\,=\,an LLM selector rates each candidate for the question. RB\,=\,ReasoningBank; HF\,=\,HealthFlow.}
\end{table}

\subsection{Reproducibility}
\label{app:reproducibility}

Agents are stochastic, through LLM sampling and live tool calls, so repeated runs differ. Where independent runs of the same configuration exist, we report how many; otherwise a result comes from a single run. Every experiment keeps its run records and a snapshot of the memory after each iteration.

\end{document}